\documentclass[letterpaper,10pt,conference]{classes/ieeeconf}

\IEEEoverridecommandlockouts
\usepackage{graphicx}
\usepackage{etoolbox}
\usepackage{amsmath,amssymb,bm}
\usepackage{booktabs}
\usepackage{cite}
\usepackage[hidelinks]{hyperref}
\usepackage{tikz}
\usepackage{xcolor}
\usepackage{lipsum}
\usepackage{tikz}
\usepackage{here}
\usepackage{cuted}
\usepackage{caption}
\usepackage{pbalance}
\usepackage{balance}
\usepackage{lettrine}
\usepackage{xcolor}
\usepackage{booktabs}
\usepackage{tabularx}
\usepackage{array}
\usepackage{pifont}
\usepackage{threeparttable}
\usepackage{multirow}

\title{LiV3R: Unified Feed-Forward Transformer for Universal Registration Across LiDAR and Vision}

\makeatletter
\patchcmd{\@maketitle}{\vskip0.25in}{\vskip0pt}{}{%
    \PackageError{liv3r}{Could not adjust title top spacing}{Check the ieeeconf title definition.}}
\patchcmd{\@maketitle}{\vskip1.0em}{\vskip0.5em}{}{%
    \PackageError{liv3r}{Could not adjust title-author spacing}{Check the ieeeconf title definition.}}
\makeatother

\author{%
Toyozo~Shimada$^{1}$, Kenji~Koide$^{2}$, Aoki~Takanose$^{2}$, Taku~Okawara$^{2}$, Mizuho~Aoki$^{2}$, \\Shuji~Oishi$^{2}$, Masashi~Yokozuka$^{2}$, and Hisashi~Date$^{1}$%
\thanks{$^{1}$Toyozo~Shimada and Hisashi~Date are with Institute of Systems and Information Engineering, University of Tsukuba, Japan}%
\thanks{$^{2}$Kenji~Koide, Aoki~Takanose, Shuji~Oishi, and Masashi~Yokozuka are with the Dept. of Information Technology and
Human Factors, AIST, Japan}%
}

\IEEEaftertitletext{\vspace{-\baselineskip}}

\begin{document}

\maketitle
\thispagestyle{empty}
\pagestyle{empty}
\bstctlcite{IEEEexample:BSTcontrol}
\setlength\floatsep{6pt}
\setlength\textfloatsep{6pt}
\begin{abstract}
This paper presents LiV3R, a unified feed-forward registration model that supports both RGB camera and LiDAR inputs.
LiV3R builds upon MapAnything, a feed-forward transformer-based 3D reconstruction model, and adapts its strong geometric reasoning capability to LiDAR observations.
To enable LiDAR adaptation without requiring large-scale image--LiDAR pair datasets, we introduce a cost-efficient training strategy that first pretrains the model using pseudo-LiDAR data generated from existing RGB-D datasets and then fine-tunes it on a relatively small amount of real LiDAR data.
We further introduce a dedicated LiDAR encoder that jointly encodes intensity, geometric cues, and sparsity information into the shared feature space.
Through extensive ablation studies, we show that early injection of LiDAR sparsity, combined with joint encoding of intensity and geometric cues, yields effective LiDAR representations for registration.
LiV3R directly estimates relative sensor poses in a single forward pass without explicit cross-modal correspondence search or pose estimation, and supports arbitrary pairs of image and point cloud inputs within a single model.
Experiments on the R$^3$LIVE dataset demonstrate registration accuracy competitive with task-specific methods.
\end{abstract}


\section{Introduction}
\label{sec:introduction}
Recovering a geometrically consistent 3D scene from a set of observations is a fundamental problem in computer vision and robotics.
Recent feed-forward 3D reconstruction models such as DUSt3R\cite{Wang_2024}, VGGT\cite{Wang_2025}, and MapAnything\cite{Keetha_2026} have shown that this problem can be addressed directly from RGB images through a single forward pass.
A key factor behind their success is the large-scale training of Transformer-based architectures\cite{vaswani2017attention}, which gives the models strong geometric reasoning capabilities.
As a result, these models can reconstruct 3D scenes in a common coordinate frame even when the overlap of between views is extremely small or absent.
\begin{figure}[t]
    \centering
    \includegraphics[
        width=\columnwidth,
        keepaspectratio
    ]{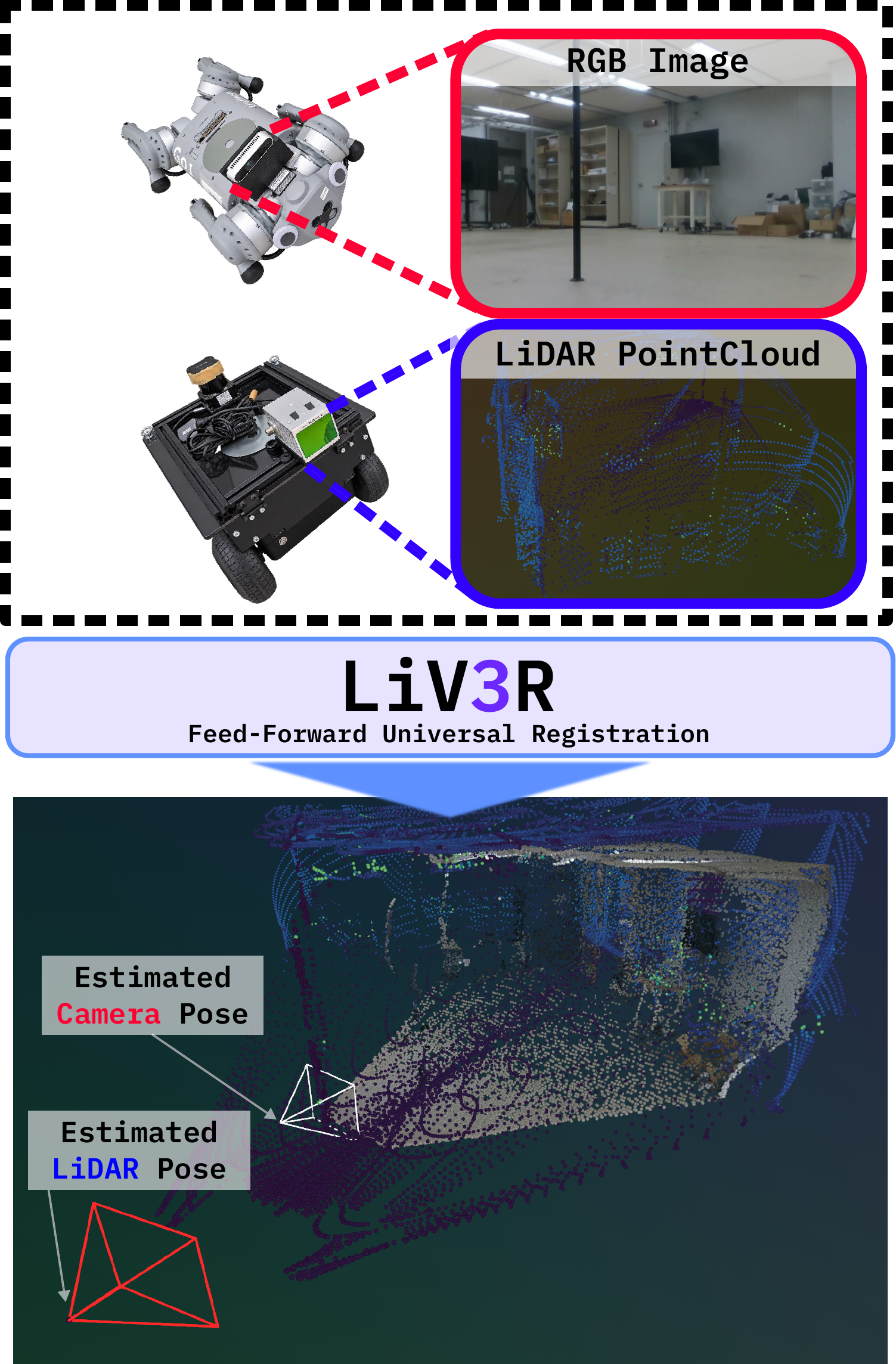}
    \caption{LiV3R inference results on our in-house dataset collected using robots equipped with heterogeneous camera and LiDAR configurations. LiV3R registers cross-modal sensor observations in a single forward pass.}
    \label{fig:teaser}
\end{figure}
Beyond reconstruction accuracy, these models also exhibit remarkable relative pose estimation capabilities.
Since recovering a geometrically consistent 3D scene fundamentally relies on reasoning about the geometric relationships between observations, accurate relative pose estimation naturally emerges as a core capability of such models.\\
\indent While these models have achieved considerable success in the visual domain, extending their geometric reasoning to heterogeneous sensing modalities remains unexplored.
In robotics, observations are acquired not only by cameras but also by LiDARs, and integrating them into a common spatial representation is essential for unified scene understanding.
Among such cross-modal problems, image-to-point cloud registration (I2P), which estimates the relative pose between a monocular image and a LiDAR point cloud, has been one of the most extensively studied\cite{Li_2021}\cite{Ren_2023}.
Conventional I2P methods typically extract features\cite{Feng_2019}, establish 2D-3D correspondences, and estimate the relative pose using an outlier resilient estimator.\\
\indent A straightforward approach to adapt learning-based models into such tasks would be to collect a large-scale dataset containing heterogeneous modalities and train the model directly on it.
However, compared with images, LiDAR data are relatively scarce and costly to acquire, and collecting large-scale image-LiDAR pair datasets with diverse sensor configurations remains particularly challenging.
We therefore seek a more cost-efficient approach to multimodal adaptation.
Recent studies have shown that models pretrained on large-scale image datasets can be effectively adapted to other sensing modalities\cite{https://doi.org/10.48550/arxiv.2602.06203}.\\
\indent Motivated by these findings, we extend MapAnything\cite{Keetha_2026} to support LiDAR inputs through two key components: 1) a dedicated LiDAR encoder and 2) a cost-effective pretraining strategy.
First, building upon MapAnything, we represent the LiDAR point cloud as a stack of projected intensity, ray direction, and depth tensors in image space.
We further introduce a dedicated LiDAR encoder that jointly encodes these cues, enabling unified reasoning over LiDAR and visual observations.
Based on a thorough ablation study, we show that early injection of LiDAR sparsity, together with joint encoding of intensity and geometric cues, is effective for mapping point clouds into the shared feature space.
Second, to adapt the model to LiDAR inputs without requiring large-scale image--LiDAR paired datasets, we introduce a pretraining strategy based on pseudo-LiDAR data generated from existing RGB-D datasets, followed by fine-tuning on a relatively small amount of real LiDAR data.
By employing the training strategy that mixes pseudo LiDAR data and original RGB images, this model naturally enables cross-modal inference for LiDAR and camera inputs.
Through experiments on the R$^3$LIVE dataset\cite{Lin_2022}, we demonstrate that the proposed training strategy using pseudo-LiDAR data and the LiDAR Encoder efficiently project point cloud information into a shared latent space, enabling highly accurate cross-modal pose estimation.
The contribution of this paper is three-fold:
\begin{itemize}
    \item We propose LiV3R, a unified feed-forward transformer that supports registration across arbitrary combinations of RGB images and LiDAR point clouds.
    \item We propose a cost-efficient pretraining strategy that reduces the need for large-scale real LiDAR data by leveraging pseudo-LiDAR data generated from existing RGB-D datasets. By jointly training on image and LiDAR observations, the model acquires cross-modal capability within a single unified framework.
    \item Through extensive ablation studies, we systematically investigate effective LiDAR encoder designs and find that jointly encoding intensity, geometric cues, and sparsity information, while injecting the sparsity mask at an early stage, provides the most balanced performance for LiDAR-based registration.
\end{itemize}


\section{Related Work}
\label{sec:related_work}
\subsection{Image-to-Point Cloud Registration}
Image-to-point cloud (I2P) registration is a challenging task because it requires aligning two fundamentally different modalities.
Most existing methods follow a correspondence-based pipeline, where cross-modal features are first extracted and matched, and the relative pose is subsequently estimated using geometric optimization.
2D3D-MatchNet\cite{Feng_2019} learns descriptors for image and point cloud keypoints, while CorrI2P\cite{Ren_2023} establishes dense 2D--3D correspondences within overlapping regions.
CoFiI2P\cite{Kang_2024} further improves correspondence estimation through a coarse-to-fine matching strategy.
More recently, FreeReg\cite{wang2024freereg} maps heterogeneous observations into a shared feature space using pretrained models, reducing the need for task-specific cross-modal feature learning.\\
\indent Unlike these approaches, our method trains a feed-forward transformer model to directly regress the relative sensor pose from cross-modal inputs in a single forward pass.
Furthermore, unlike task-specific registration methods, our training strategy enables a single model to perform registration across any combination of image and point cloud inputs.
\begin{figure*}[t]
    \centering
    \vspace{0.5em}
    \includegraphics[
        width=\textwidth,
        keepaspectratio
    ]{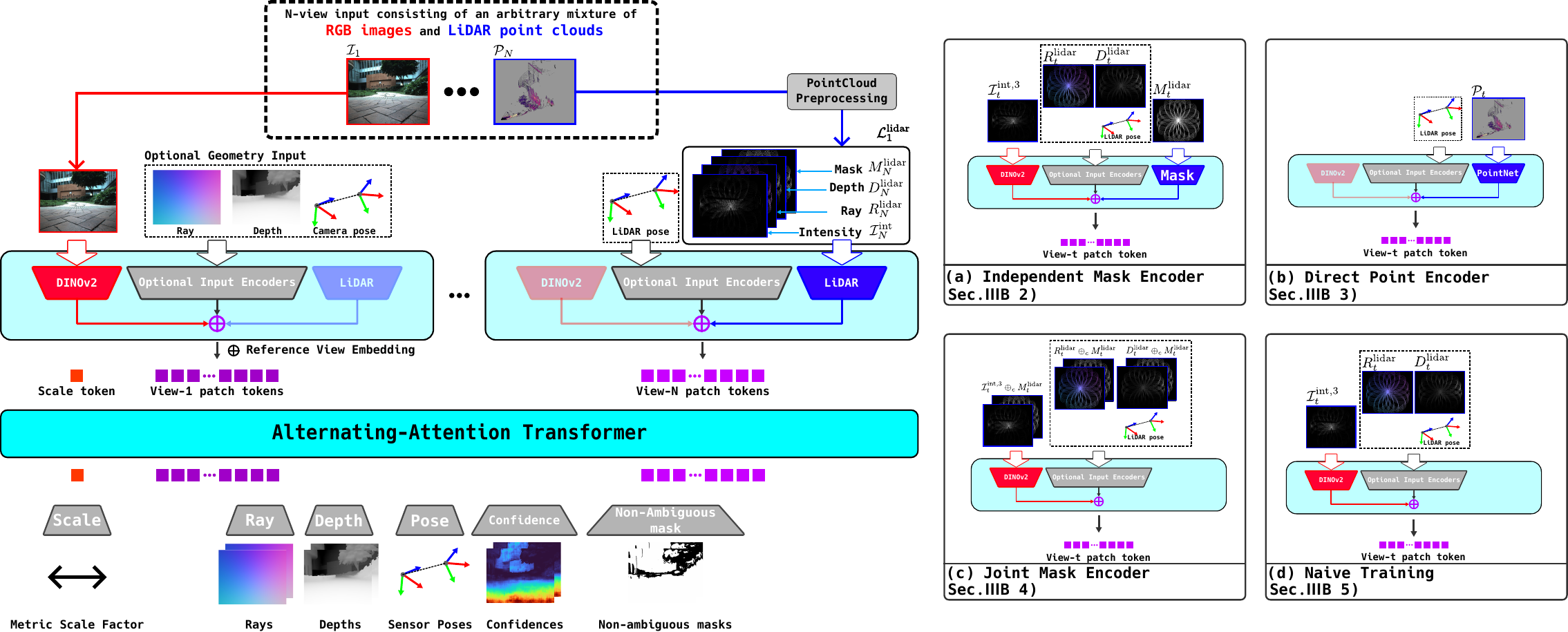}
    \caption{Overview of the proposed architecture. Given $N$ inputs consisting of RGB images, LiDAR point clouds, and their corresponding optional geometric inputs, the model projects each modality into a shared latent space using modality-specific encoders. For LiDAR inputs, preprocessing generates a single-channel intensity image, ray directions, depth, and a sparsity mask. These representations are stacked and jointly fed into the LiDAR encoder. To identify an effective encoding strategy for LiDAR inputs, we design and evaluate four ablation variants shown in (a) to (d).}
    \label{fig:architecture}
\end{figure*}
\subsection{Feed-Forward 3D Reconstruction}
\indent Recent feed-forward 3D reconstruction models have demonstrated remarkable capability in recovering scene geometry and camera poses directly from images without relying on conventional multi-stage geometric pipelines.
DUSt3R\cite{Wang_2024} introduced a pointmap-based estimation that directly regresses dense 3D points from a pair of uncalibrated images, enabling several geometric tasks, including depth estimation, camera pose estimation, and dense 3D reconstruction, within a unified framework.
Building upon DUSt3R, MASt3R\cite{Leroy_2024} further improves its image matching capability by introducing an additional dense feature head and a matching objective, achieving robust correspondence estimation even under large viewpoint changes.
VGGT\cite{Wang_2025} extends this paradigm to multi-view reconstruction and jointly predicts camera parameters, depth maps, point maps, and point tracks from an arbitrary number of input images in a single feed-forward pass.
More recently, MapAnything\cite{Keetha_2026} introduces a unified feed-forward reconstruction framework that accepts not only images but also optional geometric conditions, such as camera intrinsics, poses, depth maps, and partial reconstructions, enabling a single model to address a wide range of 3D vision tasks.
These advances demonstrate that large-scale pretraining enables a single reconstruction model to acquire strong and generalizable geometric priors across diverse scenes and tasks.\\
\indent In this work, we aim to extend the rich correspondence reasoning capabilities acquired through large-scale pretraining on the image modality to the LiDAR modality, thereby leveraging visual pretraining to enable effective generalization across sensor modalities.

\section{Proposed Method}
\label{sec:method}
\subsection{Overview}
Fig.~\ref{fig:architecture} shows an overview of the proposed system.
This model takes as inputs $N = L + M$ mixture set of RGB images $\mathbf{I} \triangleq \{\mathcal{I}_t\}_{t=1}^{L}, \mathcal{I}_t \in \mathbb{R}^{3\times H\times W}$ and LiDAR point clouds with corresponding intensity $\mathbf{P} \triangleq \{\mathcal{P}_t, \mathcal{A}_t\}_{t=1}^{M}, \mathcal{P}_t \in \mathbb{R}^{3\times N_p}, \mathcal{A}_t \in \mathbb{R}^{N_p}$, and reconstruct 3D scene in each view in a single feed-forward pass.
Then, our model can be represented as a function $g(\cdot)$ as follows:
\begin{align}
    (\tilde{s},\{\tilde{R}_t, \tilde{D}_t, \tilde{T}_t, \tilde{C}_t, \tilde{M}_t^\text{non--ambiguous}\}_{t=1}^{N}) = g(\mathbf{I}, \mathbf{P}, \mathbf{O})
\end{align}
where the left hand side is prediction of the model, and $\mathbf{O} \triangleq \{O_t\}_{t=1}^{N}$ is optional geometric input which can contain depth maps, camera intrinsics, camera poses.
$\tilde{R}_t \in \mathbb{R}^{3\times{H}\times{W}}, \tilde{D}_t \in \mathbb{R}^{1\times{H}\times{W}}$ denote the scaled-normalized ray direction and the depth map respectively.
$\tilde{T}_t \triangleq [p_t, q_t] \in \mathbb{R}^7$ represents sensor translation vector and quaternion in $t$-th frame with respect to the reference view coordinate.
$\tilde{C}_t \in \mathbb{R}^{1\times{H}\times{W}}$ represents a global pointmap confidence and $\tilde{M}_t^\text{non--ambiguous} \in \{0,1\}^{1\times{H}\times{W}}$ represents non-ambiguous class for depth.
$\tilde{s}$ represents predicted metric scale factor in input sequence.
We can compose metric 3D scene in world frame $\tilde{\mathbf{G}}^\text{metric}_t$ for each view using these predictions:
\begin{align}
    \tilde{\mathbf{G}}^\text{metric}_t = \tilde{s}\cdot\tilde{T}_t\cdot\tilde{R}_t\cdot\tilde{D}_t.
\end{align}
\indent Optional geometric inputs are auxiliary cues inherited from MapAnything and are not mandatory at inference time.
In this work, they are enabled only during training and are not used for evaluation or inference.
For image views, ray directions, depth, and camera pose may be provided as optional inputs.
LiDAR views are treated similarly, although the available optional inputs depend on the architecture.\\
\indent To fully exploit the strong correspondence reasoning capability of the visual feed-forward transformer model and adapt it to cross-modal inference, we project the input point cloud onto the image plane using a camera model and construct an intensity image $\mathcal{I}_t^\text{int} \in \mathbb{R}^{1\times H\times W}$, where each valid pixel stores the corresponding LiDAR intensity value.
The resulting intensity image is then used together with geometric features for inference.
In summary, the input point cloud $\mathcal{P}_t$ is preprocessed as follows:
\begin{align}
    {\mathcal{I}_t^\text{int}, R_t^\text{lidar}, D_t^\text{lidar}, M_t^\text{lidar}} &= \text{preprocess}({\mathcal{P}_t,\mathcal{A}_t})
\end{align}
where $R_t^\text{lidar} \in \mathbb{R}^{3\times H\times W}$ and $D_t^\text{lidar} \in \mathbb{R}^{1\times H\times W}$ denote the ray directions and the corresponding depths, respectively, both derived from the LiDAR point cloud.
The binary sparsity mask $M_t^\text{lidar} \in \{0,1\}^{H\times W}$ indicates the pixels onto which LiDAR points are projected.
\subsection{Architecture}
We follow the architecture of MapAnything\cite{Keetha_2026}, and adopt the Alternating-Attention Transformer as a powerful backbone for capturing dense intra- and inter-frame relationships.
The network alternates between frame-wise attention, which models local dependencies within each frame, and global attention, which enables information exchange across multiple frames.
By stacking these attention blocks for $L$ layers (e.g., $L=8$), the model efficiently captures both local geometric features and global contextual relationships.\\
\indent In particular, our model is built upon the encoder and decoder-head architecture of MapAnything.
To investigate how point cloud inputs should be incorporated into this architecture for I2P registration, as well as at which stage the sparsity of point cloud observations should be introduced, we design and evaluate several encoder architectures and training strategies described in Secs.~\ref{sec:lidar_encoder}--\ref{sec:naive_training}.
\subsubsection{\textbf{Dedicated LiDAR Encoder}}
\label{sec:lidar_encoder}
This is the most intuitive encoder type that simply concatenates intensity, ray, depth, and sparsity mask to represent a point cloud.
Fig.~\ref{fig:architecture}(left) shows the LiDAR encoder $\mathbb{E}_\text{lidar}(\cdot)$ defined as:
\begin{align}
    f^\text{lidar}_t &= \mathbb{E}_\text{lidar} (\mathcal{L}_t)\\
    \mathcal{L}_t &= \textbf{Concat}(\mathcal{I}_t^\text{int}, R_t^\text{lidar}, D_t^\text{lidar}, M_t)
\end{align}
where $\mathcal{L}_t \in \mathbb{R}^{6\times H\times W}$ denotes the six-channel LiDAR representation obtained by concatenating the intensity image, ray direction, depth along the ray, and sparsity mask.
For encoder network $\mathbb{E}_\text{lidar}$, we employed shallow CNN-based network\cite{Mou_2024} likewise the ray and depth encoder.
This encodes LiDAR information to the patch tokens $f^\text{lidar}_t \in \mathbb{R}^{1536\times{H/14}\times{W/14}}$.
By hiring this, we expect that the model can learn both of visual and geometric feature.

\subsubsection{\textbf{Independent Mask Encoder}}
\label{sec:independent_mask_encoder}
This encoder only tokenizes the sparsity mask of the LiDAR input, and intended to be used along with other encoders for the image modality.
Fig.~\ref{fig:architecture}(a) shows the independent mask encoder $\mathbb{E}_\text{mask}(\cdot)$ as:
\begin{align}
    f^\text{mask}_t = \mathbb{E}_\text{mask} (M_t^\text{lidar})
\end{align}
where $f^\text{mask}_t \in \mathbb{R}^{1536\times{H/14}\times{W/14}}$ is patch tokens encoding the LiDAR sparsity information.
Likewise the dedicated LiDAR encoder $\mathbb{E}_\text{lidar}$, we employed shallow CNN-based network.
In this configuration, the single-channel intensity image $\mathcal{I}^{\mathrm{int}}_t \in \mathbb{R}^{1\times H\times W}$ is replicated along the channel dimension to construct a three-channel grayscale image $\mathcal{I}^{\mathrm{int},3}_t \in \mathbb{R}^{3\times H\times W}$.
The resulting image is then directly fed into the default DINOv2\cite{https://doi.org/10.48550/arxiv.2304.07193} image encoder.
By explicitly encoding the sparsity mask in a separate branch, we aim to provide the model with information about which image regions contain valid LiDAR observations.

\subsubsection{\textbf{Direct Point Encoder}}
\label{sec:direct_encoder_encoder}
This encoder directly processes the 3D geometric information of the input point cloud.
Fig.~\ref{fig:architecture}(b) shows the direct point encoder $\mathbb{E}_\text{point}(\cdot)$ defined as:
\begin{align}
    f^\text{point}_t = \mathbb{E}_\text{point} (\mathcal{P}_t)
\end{align}
where $f^\text{point}_t \in \mathbb{R}^{1536}$ is patch token directly encoded point cloud.
We adopt a PointNet-based architecture\cite{Charles_2017} to extract a global geometric representation from the input point cloud.
Unlike the other variants, this architecture directly encodes the raw point cloud without first projecting it into an intensity image.

\subsubsection{\textbf{Joint Mask Encoder}}
\label{sec:concat_mask}
Unlike the Independent Mask Encoder, this variant does not introduce a dedicated encoder for the sparsity mask.
Instead, as illustrated in Fig.~\ref{fig:architecture}(c), we modify the input channels of the original MapAnything encoders so that the LiDAR sparsity mask can be jointly processed with the corresponding input.
Specifically, the mask $M_t^\text{lidar}$ is concatenated with the image $\mathcal{I}_t$, three-channel intensity image $\mathcal{I}_t^{int,3}$, and optional inputs $R_t$ and $D_t$ before encoding.
By injecting the mask at the input level, each encoder can directly distinguish observed and unobserved regions at the original spatial resolution, allowing the sparsity structure of the LiDAR observations to be preserved during feature extraction.

\subsubsection{\textbf{Naive Training}}
\label{sec:naive_training}
Under this condition, we naively train the model using RGB images $\mathcal{I}_t$ and three-channel LiDAR intensity images $\mathcal{I}_t^{\mathrm{int},3}$ without introducing any modality-specific architecture or LiDAR-specific encoder.
Both inputs are processed by the original DINOv2 image encoder during training.

\subsection{Loss Function}
Following\cite{Ren_2023}\cite{Keetha_2026}, we train our model using following losses.
Given the ground-truth supervision data and corresponding predictions, we first compute the scaling factors $\hat{z} = \| (\hat{\mathbf{G}}_i[\hat{V}_i])_{i=1}^N \| / \sum_{i=1}^N \text{count}(V_i)$ and $\tilde{z} = \| (\tilde{\mathbf{G}}_i[\tilde{V}_i])_{i=1}^N \| / \sum_{i=1}^N \text{count}(V_i)$, respectively.
where $\hat{\mathbf{G}}_i,\tilde{\mathbf{G}}_i \in \mathbb{R}^{3\times{H}\times{W}}$ denote reference frame ground truth point map and up-to-scale predicted point map for $i$-th view.
$V_i \in \{0,1\}^{H\times{W}}$ represents the valid pixel map given as supervision data and $\text{count}(\cdot)$ counts the valid pixel which is $V_i[u,v] = 1$.
Using these scaling-factors, we define the scale-invariant loss function for sensor pose as below:
\begin{align}
    \mathcal{L}_\text{trans} &= \sum_{i=1}^{N}\bigg|\bigg|\frac{\hat{p}_t}{\hat{z}} - \frac{\tilde{p}_t}{\tilde{z}}\bigg|\bigg|,\\
    \mathcal{L}_\text{rot} &= \sum_{i=1}^{N}\text{min}(\|\hat{q}_i - \tilde{q}_i\|,\|-\hat{q}_i - \tilde{q}_i\|)
\end{align}
Furthermore, we introduce the geometric loss function below:
\begin{align}
    \mathcal{L}_\text{ray} &= \sum_{i=1}^{N}\|\hat{R}_i - \tilde{R}_i\|,\\
    \mathcal{L}_\text{depth} &= \sum_{i=1}^{N}\bigg|\bigg|f_\text{log}\bigg(\frac{\hat{D}_i}{\hat{z}}\bigg) - f_\text{log}\bigg(\frac{\tilde{D}_i}{\tilde{z}}\bigg)\bigg|\bigg|.
\end{align}
where $f_\text{log}(x) \triangleq (x/\|x\|)\cdot\text{log}(1+\|x\|)$ represents log-map which converts scale to log-space.
Additionally, we also introduce the pointmap loss as shown below:
\begin{align}
    \mathcal{L}_\text{l\_pmap} &= \sum_{i=1}^{N}\bigg|\bigg|f_\text{log}\bigg(\frac{\hat{\mathbf{X}}_i}{\hat{z}}\bigg) - f_\text{log}\bigg(\frac{\tilde{\mathbf{X}}_i}{\tilde{z}}\bigg)\bigg|\bigg|,\\
    \mathcal{L}_\text{pmap} &= \sum_{i=1}^{N}\bigg(C_i\bigg|\bigg|f_\text{log}\bigg(\frac{\hat{\mathbf{G}}_i}{\hat{z}}\bigg) - f_\text{log}\bigg(\frac{\tilde{\mathbf{G}}_i}{\tilde{z}}\bigg)\bigg|\bigg| - \alpha\text{log}(C_i)\bigg)
\end{align}
where $\hat{\mathbf{X}_i}, \tilde{\mathbf{X}_i} \in \mathbb{R}^{3\times{H}\times{W}}$ represent local point map in the coordinate frame of each $i$-th view.
$\mathcal{L}_\text{l\_pmap}$ denotes local point map loss which measures the local reconstruction accuracy for each view.
$\mathcal{L}_\text{pmap}$ represents a confidence-weighted point map loss which measures the global reconstruction accuracy, while weighting each point with its predicted confidence.
The predicted metric scale factor $\tilde{s}$ is also trained using the scale loss $\mathcal{L}_\text{scale} = \|f_\text{log}(\hat{z}) - f_\text{log}(\tilde{s}\cdot\text{sg}(\tilde{z}))\|$, where $\text{sg}(\cdot)$ denotes the stop-gradient operation, which prevents the scale loss from affecting the estimation of $\tilde{z}$.
Moreover, we also utilize a normal loss $\mathcal{L}_\text{normal}$\cite{Wang_2025_2} and a gradient matching loss $\mathcal{L}_\text{GM}$\cite{Ranftl_2022,3737916.3738604}.\\
\indent Finally, we use the following total loss $\mathcal{L}_\text{total}$:
\begin{equation}
\begin{aligned}
    \mathcal{L}_\text{total}
    &= \mathcal{L}_\text{pmap}
    + 0.1(\mathcal{L}_\text{trans} + \mathcal{L}_\text{rot}
    + \mathcal{L}_\text{ray} + \mathcal{L}_\text{depth}
    + \mathcal{L}_\text{scale}) \\
    &\quad + 0.3(\mathcal{L}_\text{normal} + \mathcal{L}_\text{GM})
    + 0.03\mathcal{L}_\text{ambiguous}.
\end{aligned}
\end{equation}
where $\mathcal{L}_\text{ambiguous}$ denotes the BCE loss for the predicted non-ambiguous class mask.
\subsection{Training}
\subsubsection{\textbf{Pretraining using only RGB-D datasets}}
\begin{figure}[t]
    \centering
    \vspace{0.5em}
    \setlength{\tabcolsep}{1.5pt}
    \begin{tabular}{cccc}
        \includegraphics[width=0.19\columnwidth]{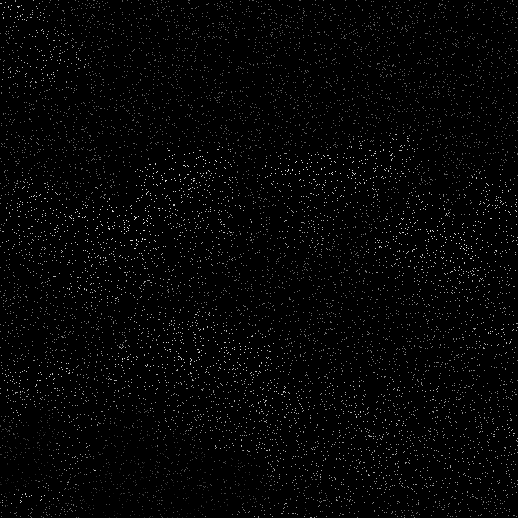} &
        \includegraphics[width=0.19\columnwidth]{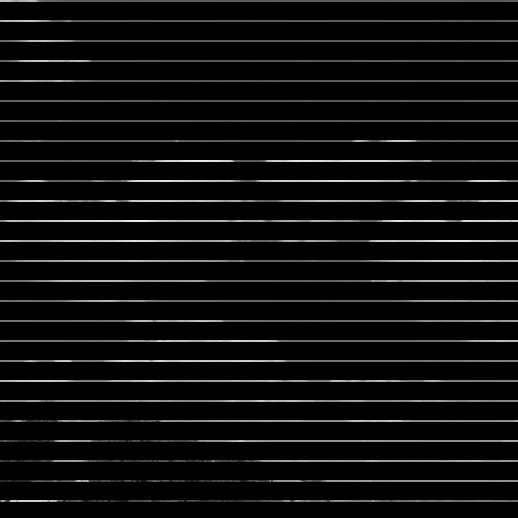} &
        \includegraphics[width=0.19\columnwidth]{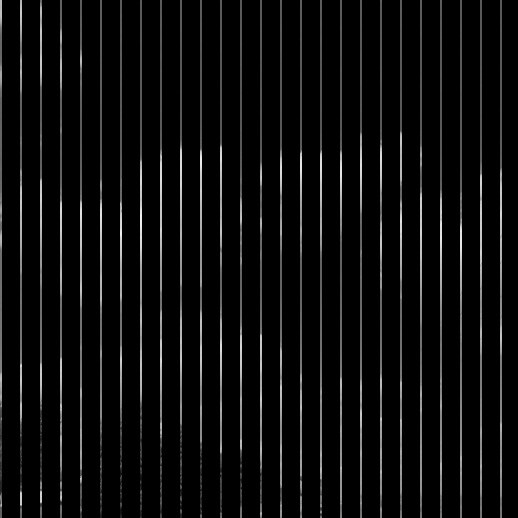} &
        \includegraphics[width=0.19\columnwidth]{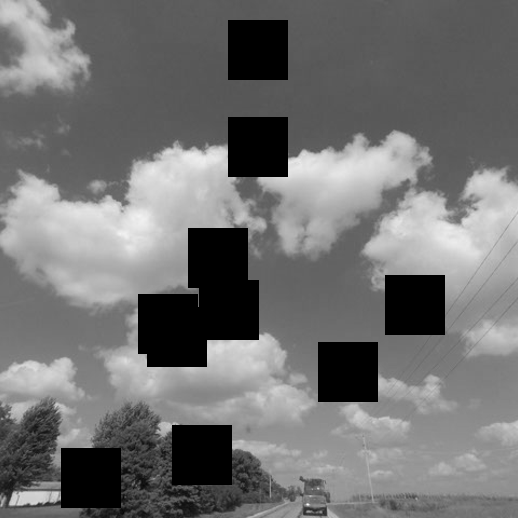} \\[-1mm]
        {\scriptsize (a) Random point} &
        {\scriptsize (b) Horizontal line} &
        {\scriptsize (c) Vertical line} &
        {\scriptsize (d) Random block}
    \end{tabular}
    \caption{Examples of the masking strategies used to generate pseudo-LiDAR inputs from RGB-D data.}
    \label{fig:mask_examples}
\end{figure}

The straightforward approach to train the cross-modal model is to collect a large dataset of LiDAR and camera data pairs with ground truth poses and dense maps.
However, such a large scale dataset with paired LiDAR and camera data is hard to collect.
Therefore, we first train the model with pseudo-LiDAR data generated from abundant RGB-D dataset for 3D reconstruction.
We first convert the images to grayscale and then apply one of four masking strategies: random point masking (Fig.~\ref{fig:mask_examples}(a)), horizontal-line masking (Fig.~\ref{fig:mask_examples}(b)), vertical-line masking (Fig.~\ref{fig:mask_examples}(c)), and block masking (Fig.~\ref{fig:mask_examples}(d)).
These masking strategies are used to adapt the model to sparse inputs.\\
\indent For pretraining, we use the RGB-D data employed for training MapAnything\cite{Keetha_2026}, consisting of 62.34 million frames from 13 datasets.
For each sequence, we randomly construct $N$-view samples with a covisibility threshold of 25\% to form the training batch.
We apply the masking procedure to half of the samples, enabling the model to learn cross-modal inference under this training setting.
In addition, following the standard MapAnything training setup, we enable optional geometric inputs only for RGB view.\\
\subsubsection{\textbf{Fine-tuning using LiDAR-Visual datasets}}
After pretraining on large-scale pseudo-LiDAR data, we further fine-tune the model using real LiDAR-visual datasets.
Specifically, we use 24 sequences from Oxford Spires\cite{Tao_2025} and 18 sequences from MCD\cite{mcdviral2024}.
Compared with the large-scale pretraining RGB-D dataset consisting of 62.34 million frames, the fine-tuning stage uses only approximately 0.22 million RGB images and 0.17 million real LiDAR scans.
These datasets include scans captured by Hesai QT64, Ouster OS1-128, and Livox Mid-70 sensors, providing diverse LiDAR scanning characteristics.
By fine-tuning on these real observations, we aim to adapt the model to realistic LiDAR scan patterns while using substantially less real data than in the pseudo-LiDAR pretraining stage.
\subsection{\textbf{Implementation Details}}
\indent We initialized the network with the pretrained MapAnything weights released under the CC BY-NC license\cite{Keetha_2026}.
For each architecture described in Sec.~\ref{sec:lidar_encoder}--\ref{sec:naive_training}, we used AdamW\cite{https://doi.org/10.48550/arxiv.1412.6980} optimizer with $\beta_1=0.9$, $\beta_2=0.95$, and a weight decay of $0.05$.
During pretraining, we set the base learning rate to $10^{-5}$, the learning rate for the RGB encoder to $5\times10^{-7}$, and that for newly introduced encoders to $10^{-4}$.
For the modified input layers in the concatenation based architecture, we used a learning rate of $10^{-5}$.
We applied linear warmup for the first 4 epochs, followed by cosine decay to $1/100$ of the maximum learning rate.
The entire network was trained for 270 epochs on 64 NVIDIA H200 GPUs, requiring approximately four days.
We then fine-tuned the model for 100 epochs using the Oxford Spires and MCD datasets.
During fine-tuning, the base learning rate is set to $10^{-6}$, while the learning rates for the RGB encoder and newly introduced encoders are set to $5\times10^{-8}$ and $10^{-5}$, respectively.
The modified input layers in the concatenation based architecture also use a learning rate of $10^{-5}$.
We apply the same 4 epoch warmup and cosine decay schedule as in pretraining.
During training, we randomized the selection and number of input views as well as their aspect ratios.
During pretraining, pseudo LiDAR inputs are generated online using randomly generated masks, whereas fine-tuning uses actual LiDAR measurements together with their corresponding observation masks.

\begin{table*}[t]

\centering
\vspace{0.5em}

\caption{Metric-scale I2P registration accuracy on R$^3$LIVE (1.2~s time offset). RRE/RTE are means over recalled pairs. RR uses thresholds $\tau_R=20^\circ$ and $\tau_t=10$~m.}

\label{tab:i2p_avia_1200000000ns_metric_registration}

\scriptsize

\setlength{\tabcolsep}{2pt}

\resizebox{\textwidth}{!}{%

\begin{tabular}{lrrrrrrrrrrrrrrr}

\toprule

 & \multicolumn{3}{c}{2D3D-MATR}
 & \multicolumn{3}{c}{FreeReg}
 & \multicolumn{3}{c}{DUSt3R}
 & \multicolumn{3}{c}{MapAnything}
 & \multicolumn{3}{c}{LiV3R(Ours)} \\

\cmidrule(lr){2-4}
\cmidrule(lr){5-7}
\cmidrule(lr){8-10}
\cmidrule(lr){11-13}
\cmidrule(lr){14-16}

Sequence
& RRE [$^\circ$] $\downarrow$ & RTE [m] $\downarrow$ & RR [\%] $\uparrow$
& RRE [$^\circ$] $\downarrow$ & RTE [m] $\downarrow$ & RR [\%] $\uparrow$
& RRE [$^\circ$] $\downarrow$ & RTE [m] $\downarrow$ & RR [\%] $\uparrow$
& RRE [$^\circ$] $\downarrow$ & RTE [m] $\downarrow$ & RR [\%] $\uparrow$
& RRE [$^\circ$] $\downarrow$ & RTE [m] $\downarrow$ & RR [\%] $\uparrow$ \\

\midrule

hku\_campus\_seq\_00
& \underline{6.57} & \underline{1.32} & 5.04
& 12.16 & 2.10 & 56.41
& 6.92 & \textbf{1.26} & \underline{71.12}
& 13.99 & 3.65 & 12.12
& \textbf{4.94} & 2.29 & \textbf{86.08} \\

hku\_campus\_seq\_01
& \underline{7.87} & \underline{1.49} & 3.64
& 12.13 & 2.54 & 57.40
& 7.96 & \textbf{1.35} & \underline{84.91}
& 13.57 & 4.51 & 13.01
& \textbf{5.02} & 2.72 & \textbf{97.55} \\

hku\_campus\_seq\_02
& \underline{6.75} & \underline{1.53} & 6.02
& 12.34 & 1.78 & 54.63
& 7.56 & \textbf{1.29} & \underline{86.81}
& 11.96 & 4.06 & 26.75
& \textbf{5.27} & 1.90 & \textbf{96.20} \\

hku\_campus\_seq\_03
& \underline{7.43} & \underline{1.30} & 5.93
& 11.79 & 2.32 & 58.66
& 7.70 & \textbf{1.29} & \underline{81.57}
& 12.45 & 3.06 & 15.76
& \textbf{5.31} & 2.13 & \textbf{89.36} \\

hku\_park\_00
& \underline{6.30} & \textbf{0.78} & 4.01
& 13.19 & 2.24 & 33.07
& 8.34 & \underline{1.11} & \underline{75.71}
& 14.44 & 4.07 & 11.77
& \textbf{5.92} & 2.82 & \textbf{91.89} \\

hku\_park\_01
& 9.12 & \underline{1.40} & 5.80
& 11.68 & 2.16 & 58.11
& \underline{8.69} & \textbf{1.31} & \underline{78.47}
& 12.51 & 2.99 & 29.41
& \textbf{6.04} & 1.66 & \textbf{95.83} \\

hkust\_campus\_00
& 7.83 & \underline{1.54} & 5.24
& 11.55 & 2.64 & 61.46
& \underline{7.51} & \textbf{1.50} & \underline{90.89}
& 12.34 & 3.58 & 34.24
& \textbf{5.23} & 2.68 & \textbf{91.18} \\

hkust\_campus\_01
& 8.20 & \underline{1.60} & 5.50
& 11.61 & 2.43 & 62.07
& \underline{7.97} & \textbf{1.51} & \underline{91.32}
& 13.24 & 3.81 & 31.91
& \textbf{5.56} & 2.84 & \textbf{91.55} \\

hkust\_campus\_02
& 8.88 & \textbf{1.23} & 6.71
& 12.19 & 2.86 & 39.80
& \underline{8.82} & \underline{1.28} & \underline{81.17}
& 12.60 & 3.71 & 43.43
& \textbf{4.52} & 2.63 & \textbf{88.43} \\

\bottomrule

\end{tabular}

}

\end{table*}
\section{Benchmarking Result}
\label{sec:experiments}
In this section, we benchmark our proposed model in two ways: LiDAR-to-Visual matching (\ref{sec:image_point_registration}) and LiDAR point cloud registration (\ref{sec:pointcloud_registration}).
Furthermore, to investigate the effect of each architecture \ref{sec:lidar_encoder}-\ref{sec:naive_training}, we also conducted ablation study (\ref{sec:ablation}).
\subsection{\textbf{Image to Point Cloud Registration}}
\label{sec:image_point_registration}
\indent We benchmark the performance of image-to-point cloud registration on R$^3$LIVE dataset\cite{Lin_2022}.
The dataset is designed for LiDAR--visual SLAM and consists of 14 sequences of varying lengths, covering both indoor and outdoor environments.
Each sequence was captured using a Livox AVIA LiDAR and a FLIR Blackfly BFS-U3-13Y3C camera.
For our benchmark, we use 9 sequences after excluding those with degeneracy in either the LiDAR or camera observations.
Since the dataset does not provide ground-truth trajectories for individual frames, we generate reference trajectories using GLIM\cite{Koide_2024}, a tightly-coupled LiDAR-IMU SLAM method, and manually inspected the result.
To obtain more accurate reference poses, we further manually refine the estimated trajectories.\\
\indent We compared the proposed model with feed forward visual reconstruction models: DUSt3R\cite{Wang_2024} and vanilla MapAnything\cite{Keetha_2026};
and image-to-point cloud registration methods: 2D3D-MATR\cite{li20232d3d} and FreeReg\cite{wang2024freereg}.
To evaluate cross-modal registration performance across temporally and spatially separated observations, for each sequence, we perform inference on all valid pairs consisting of an RGB image at time $t$ and the corresponding LiDAR point cloud captured 1.2s later at time $t+1.2$s.\\
\indent We evaluate the registration performance using the relative translation error (RTE), relative rotation error (RRE), and registration recall (RR)\cite{Kang_2024}.
Let $\hat{\mathbf{R}}_{ij}, \hat{\mathbf{t}}_{ij}$ and $\tilde{\mathbf{R}}_{ij}, \tilde{\mathbf{t}}_{ij}$ denote the rotation and translation components of the ground-truth relative pose $\hat{\mathbf{T}}_{ij}$ and the estimated relative pose $\tilde{\mathbf{T}}_{ij}$, respectively, where $\mathbf{T}_{ij}$ represents the transformation from the sensor coordinate frame at frame $i$ to that at frame $j$.
\refstepcounter{equation}
RRE and RTE are defined as: $\text{RRE} = \sum_{i=1}^3|r(i)|, \text{RTE} = \|\hat{\mathbf{t}} - \tilde{\mathbf{t}}\|$
where $\mathbf{r} = (r(1), r(2), r(3))$ represents the Euler angle vector of $\hat{\mathbf{R}}^{-1}\tilde{\mathbf{R}}$.
RR is the percentage of evaluation samples satisfying both $\text{RRE}<\tau_R$ and $\text{RTE}<\tau_t$.\\
\indent For the visual feed-forward transformer models, following the same input as our proposed method, the LiDAR point cloud is converted into intensity image and directly fed into the respective image encoders for inference.
We use the publicly released pretrained weights for each model without any additional training or fine-tuning on LiDAR intensity images.
For the I2P baseline methods, we perform inference using the publicly available pretrained weights: 2D3D-MATR uses the model pretrained on the 7-Scenes dataset, while FreeReg uses the pretrained model configured for the KITTI dataset.
Since this evaluation focuses on sensor pose estimation through image and LiDAR point cloud registration, we do not use the metric scale factors predicted by the proposed method, DUSt3R, or MapAnything.
Instead, we align their predictions to the LiDAR-based metric scale based on the median of the ratios of ground-truth and estiamated point distances.
\begin{figure}[!t]
    \centering
    \setlength{\tabcolsep}{0.8pt}
    \begin{tabular}{cccc}
        \multicolumn{4}{c}{\scriptsize Scene 1} \\[-1mm]
        \includegraphics[width=0.235\columnwidth]{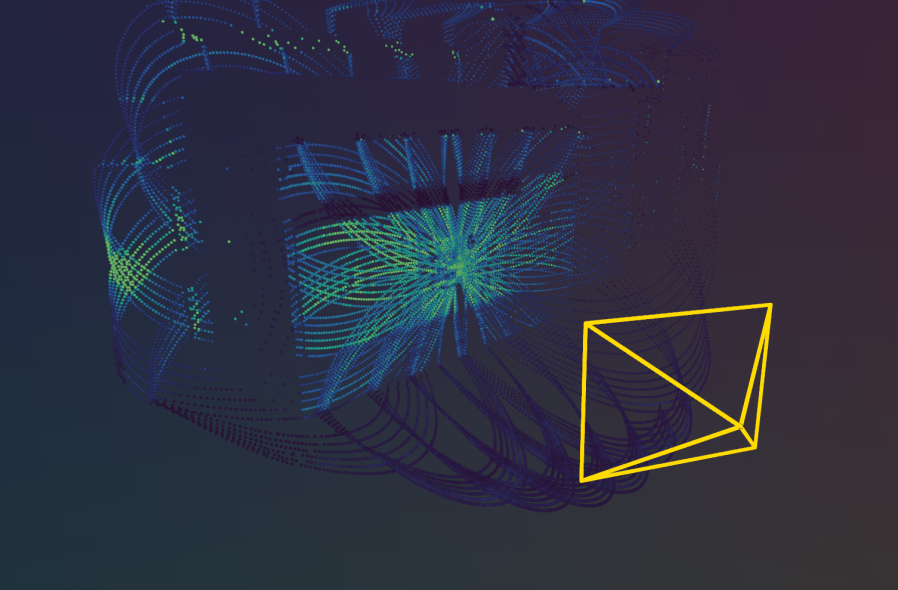} &
        \includegraphics[width=0.235\columnwidth]{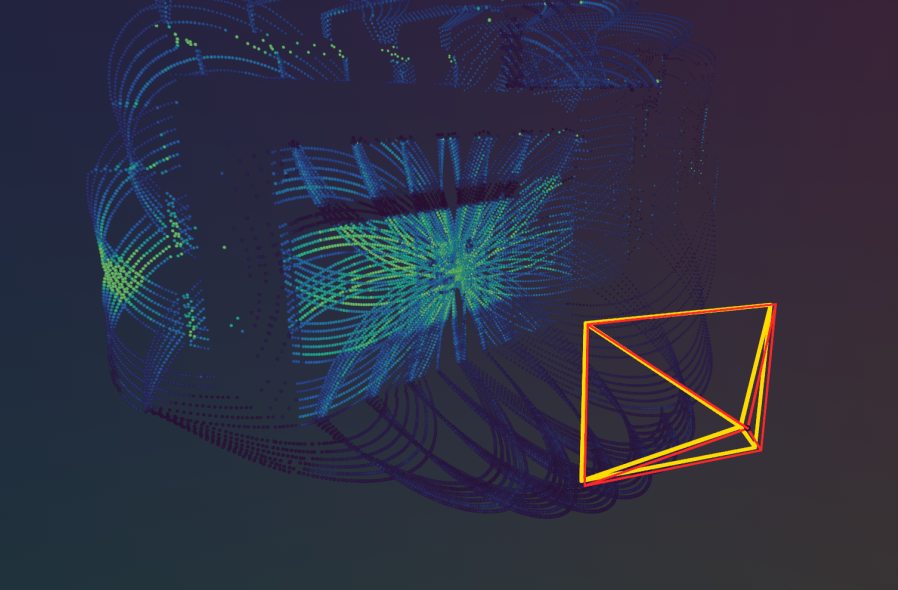} &
        \includegraphics[width=0.235\columnwidth]{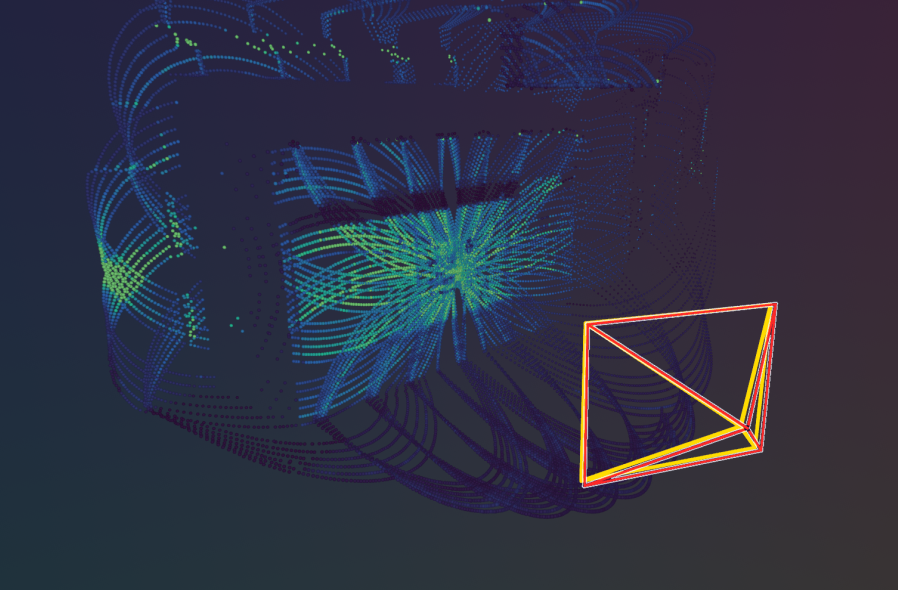} &
        \includegraphics[width=0.235\columnwidth]{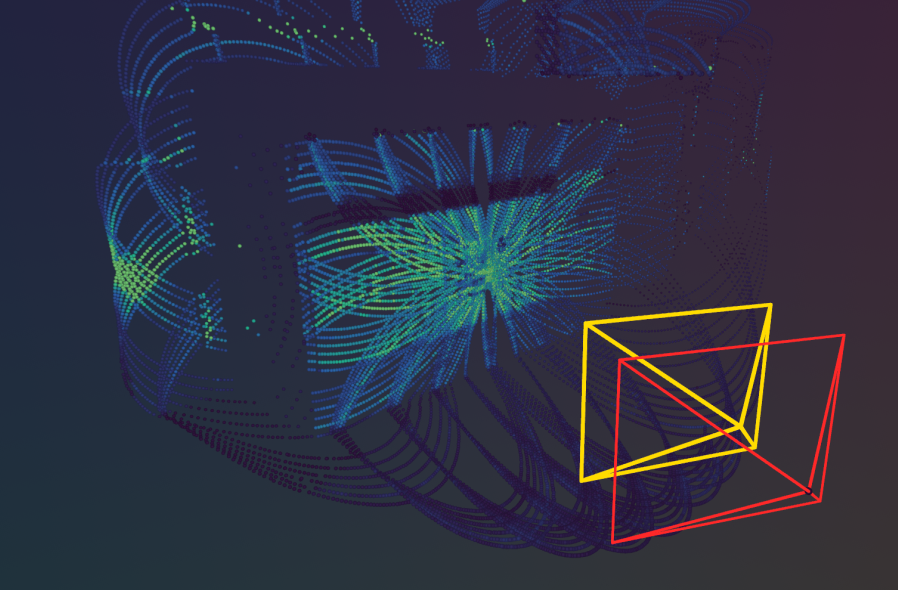} \\[-1mm]
        \includegraphics[width=0.235\columnwidth]{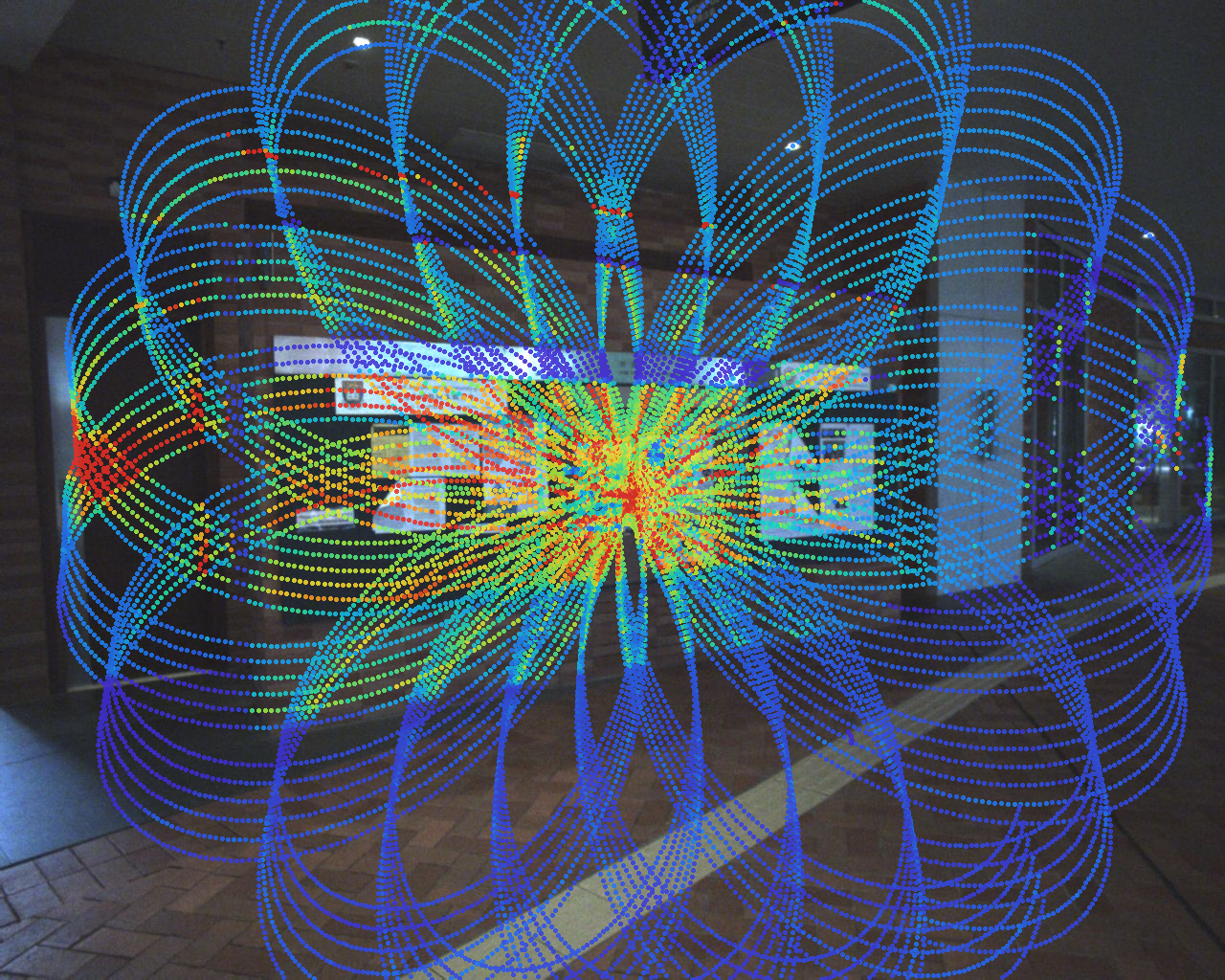} &
        \includegraphics[width=0.235\columnwidth]{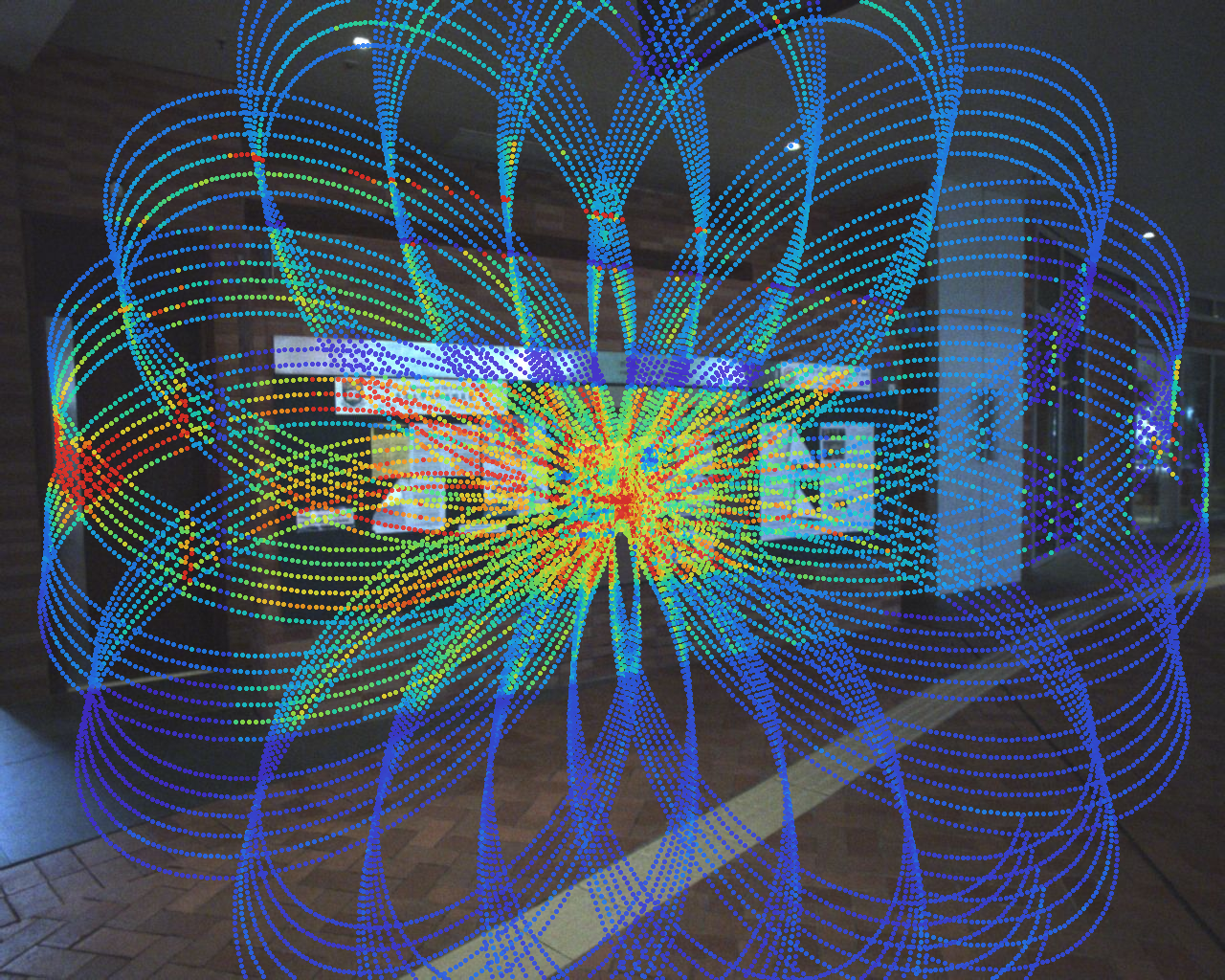} &
        \includegraphics[width=0.235\columnwidth]{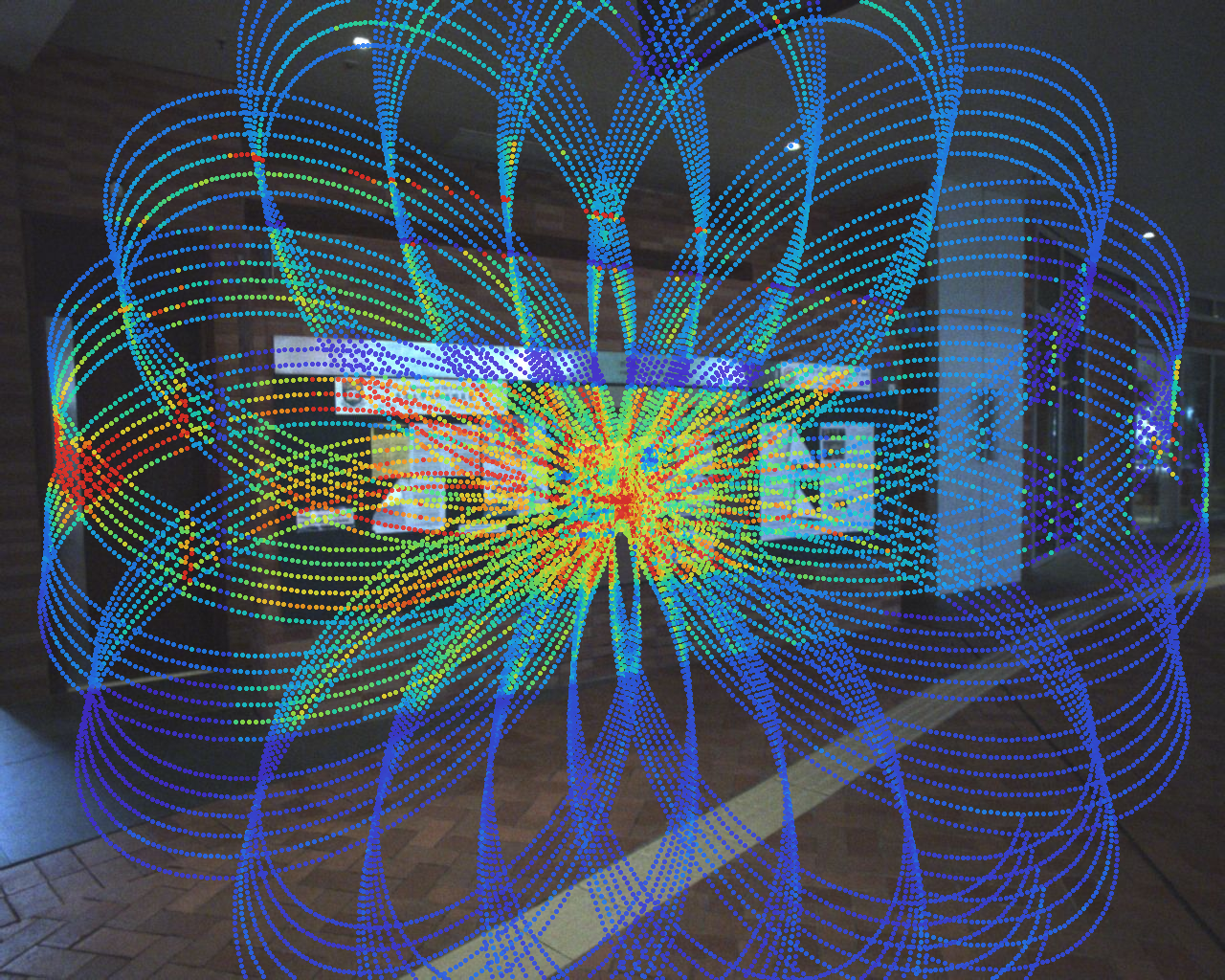} &
        \includegraphics[width=0.235\columnwidth]{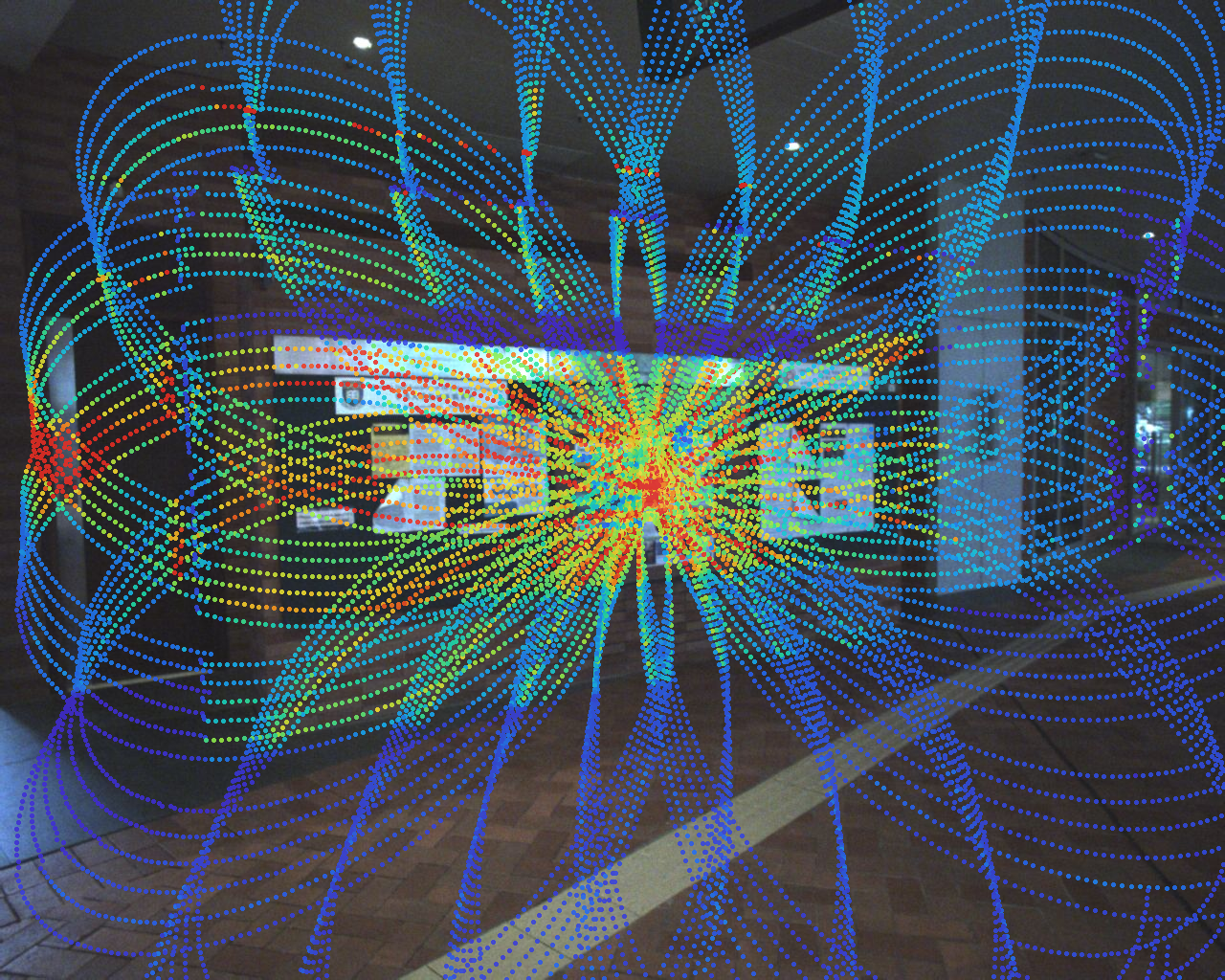} \\[-0.5mm]
        {\scriptsize (a) Ground Truth} &
        {\scriptsize (b) 2D3D-MATR} &
        {\scriptsize (c) DUSt3R} &
        {\scriptsize (d) LiV3R(Ours)} \\[1mm]
        \multicolumn{4}{c}{\scriptsize Scene 2} \\[-1mm]
        \includegraphics[width=0.235\columnwidth]{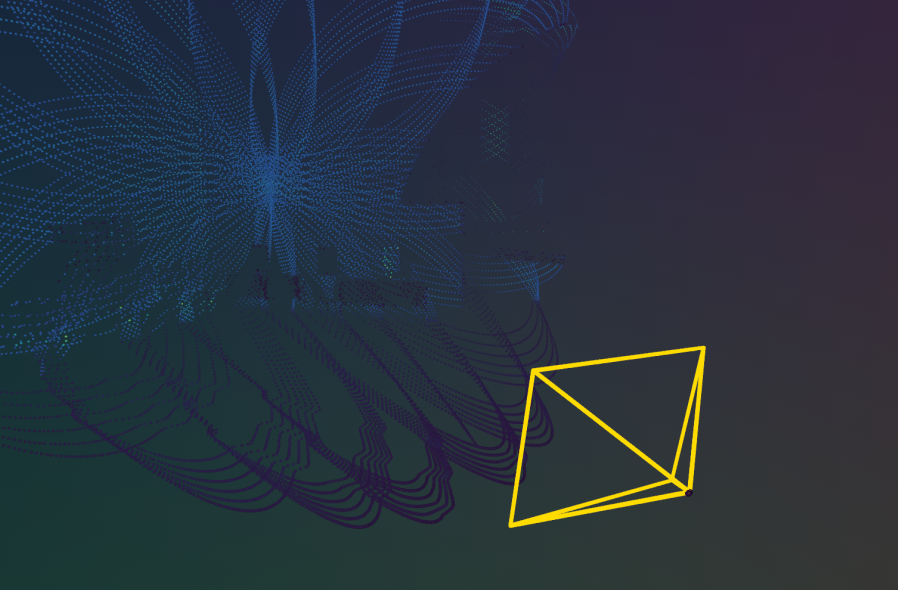} &
        \includegraphics[width=0.235\columnwidth]{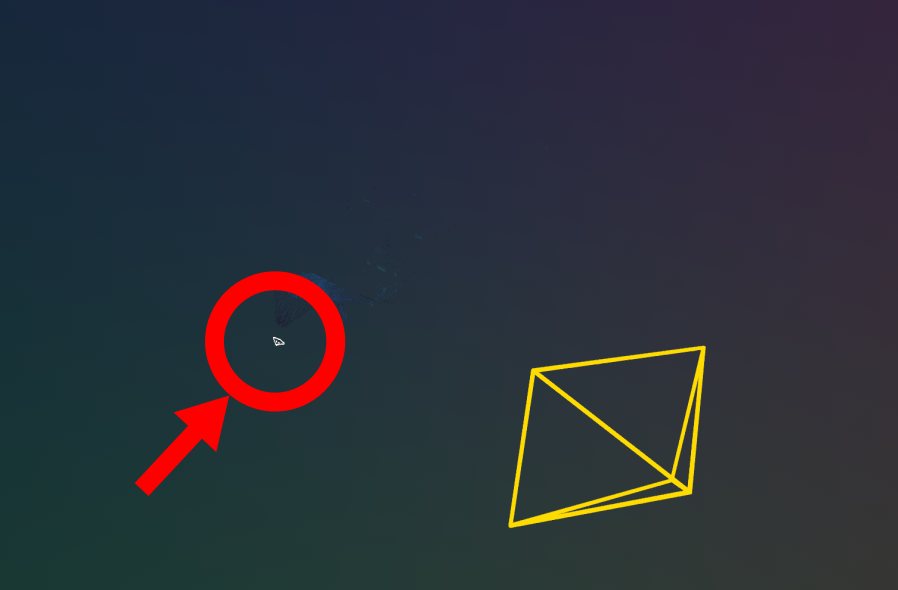} &
        \includegraphics[width=0.235\columnwidth]{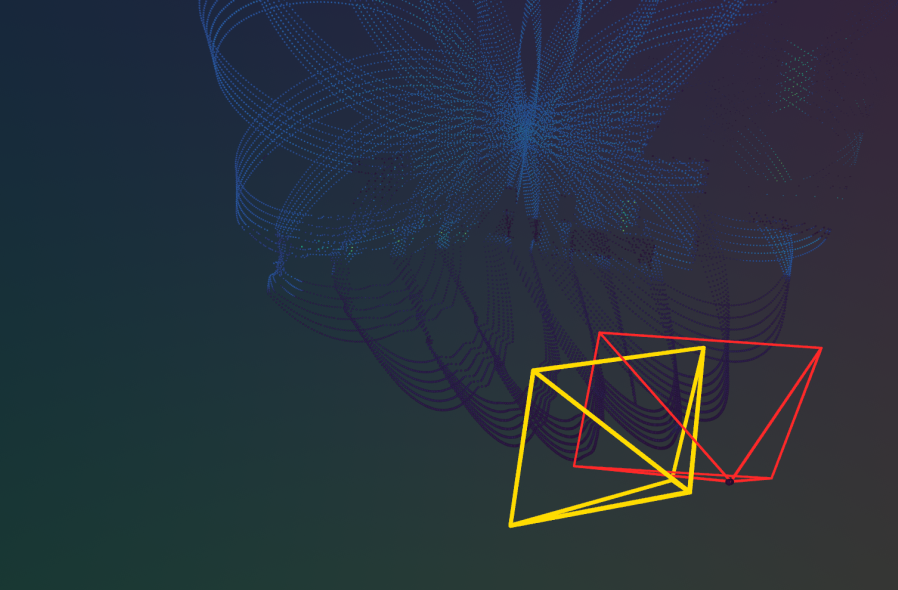} &
        \includegraphics[width=0.235\columnwidth]{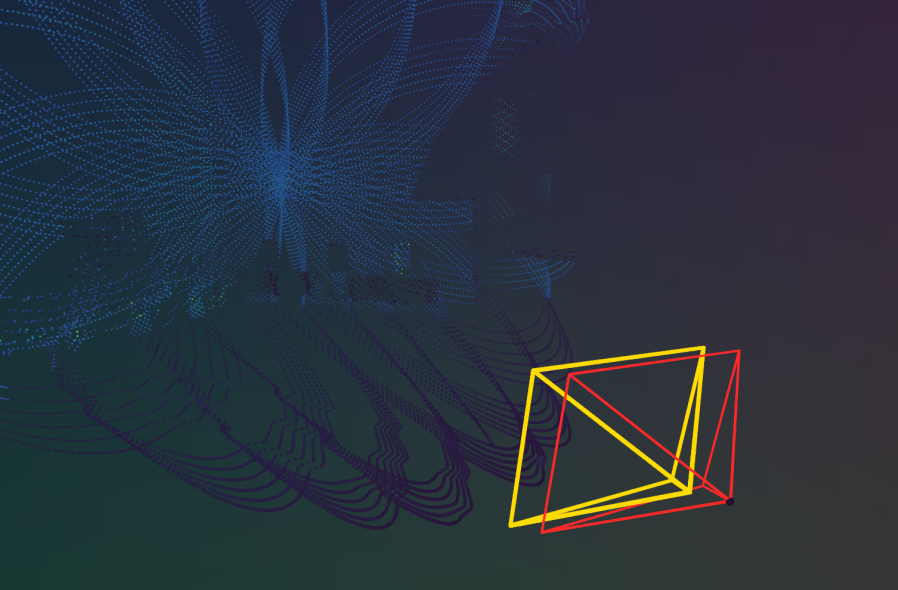} \\[-1mm]
        \includegraphics[width=0.235\columnwidth]{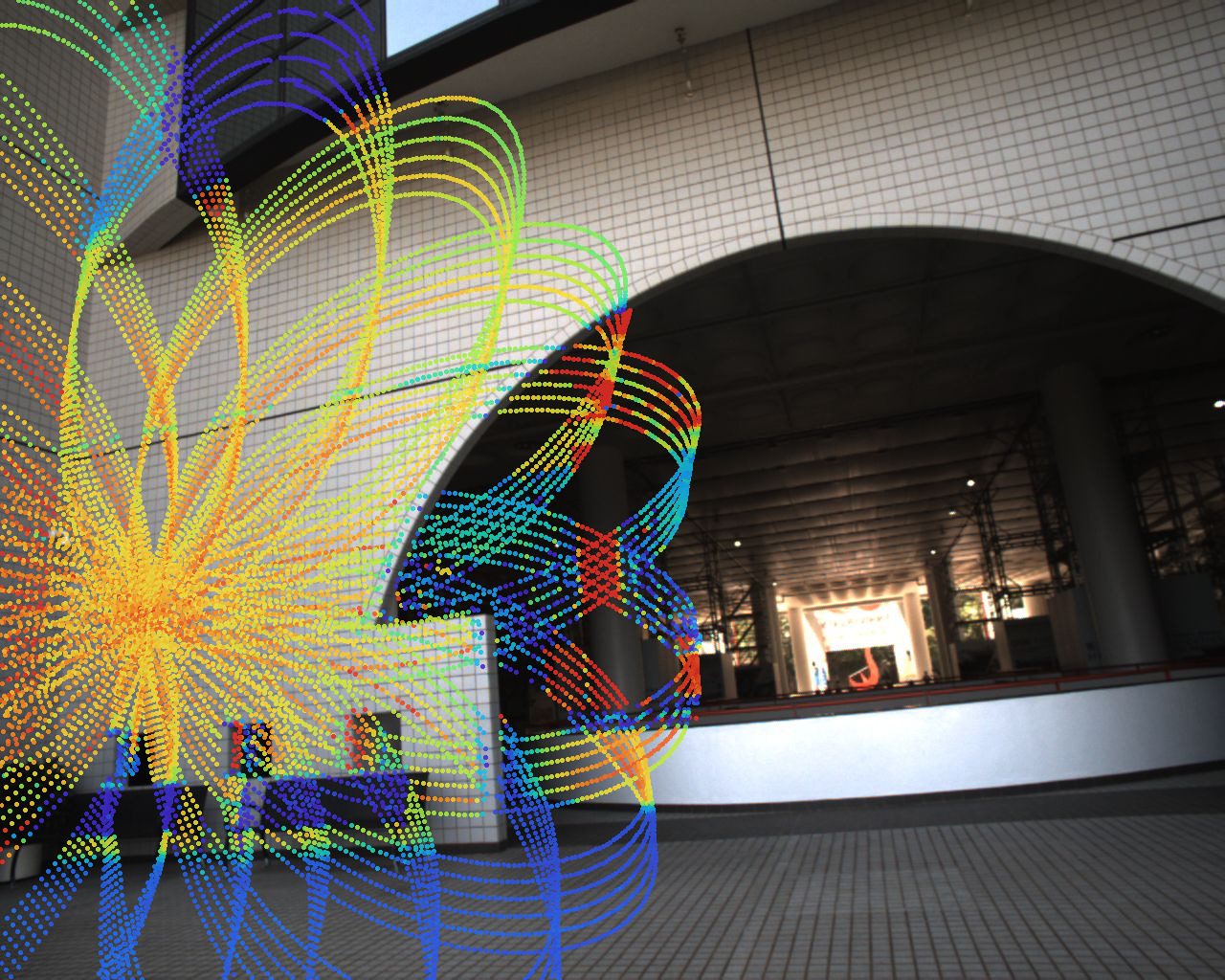} &
        \includegraphics[width=0.235\columnwidth]{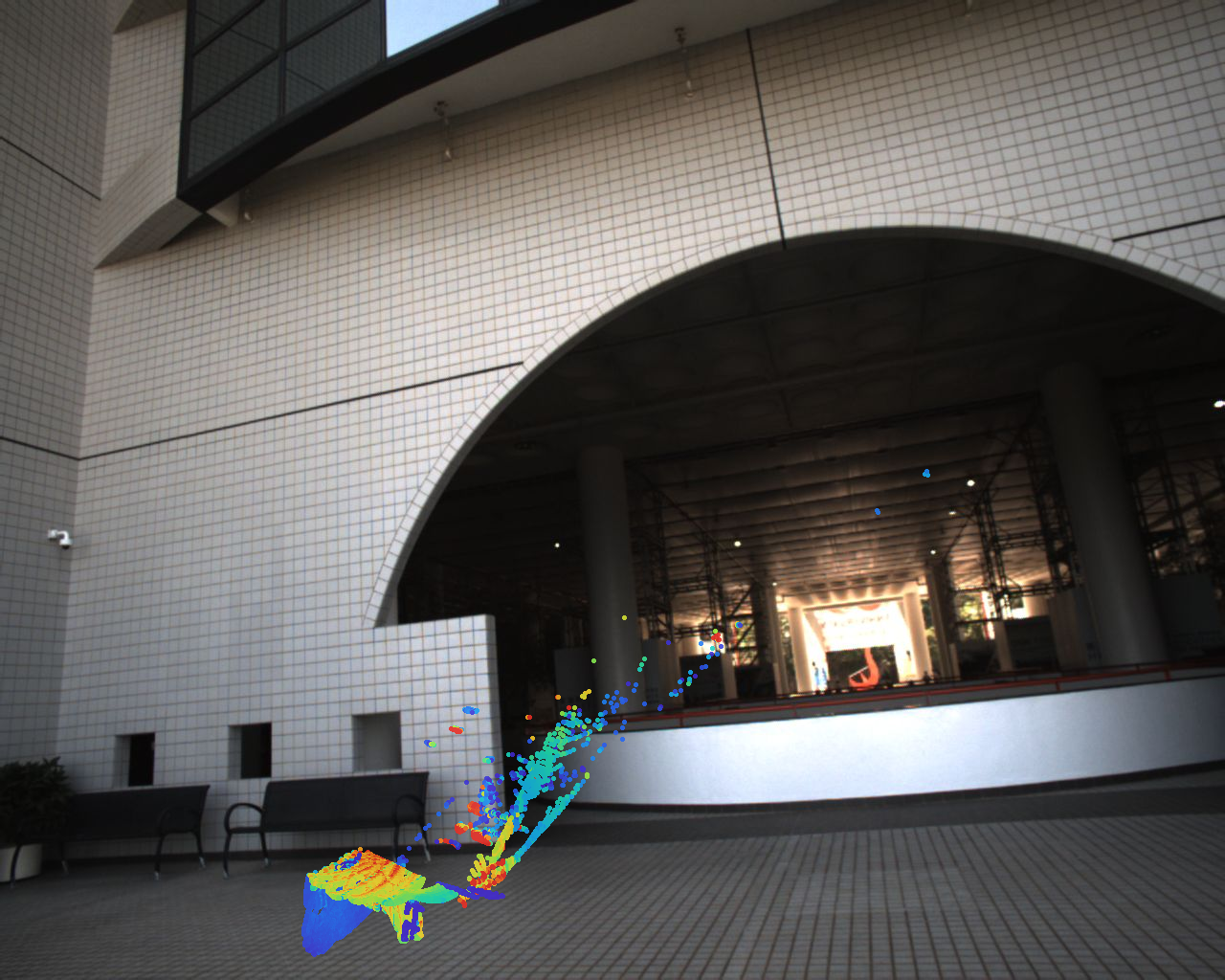} &
        \includegraphics[width=0.235\columnwidth]{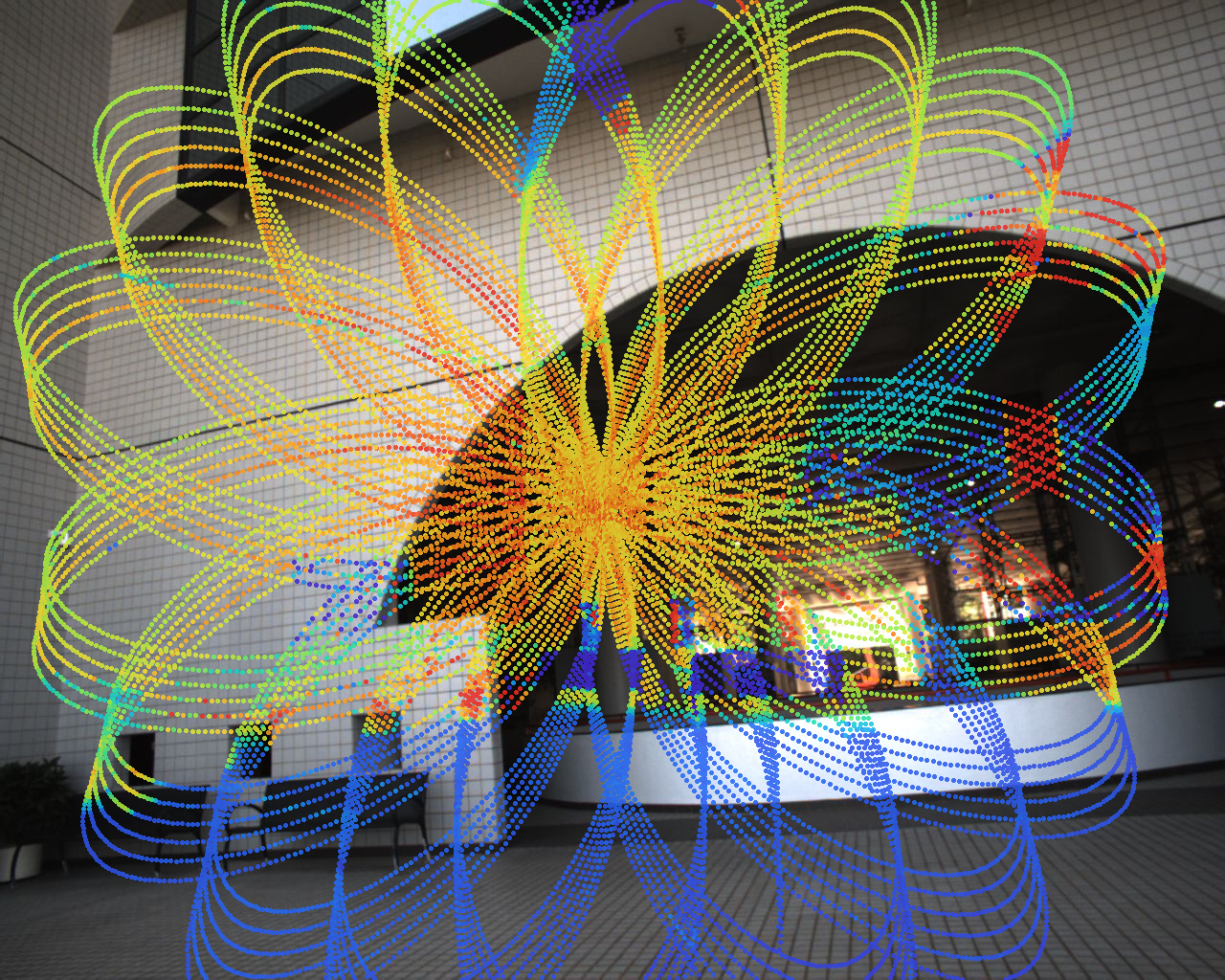} &
        \includegraphics[width=0.235\columnwidth]{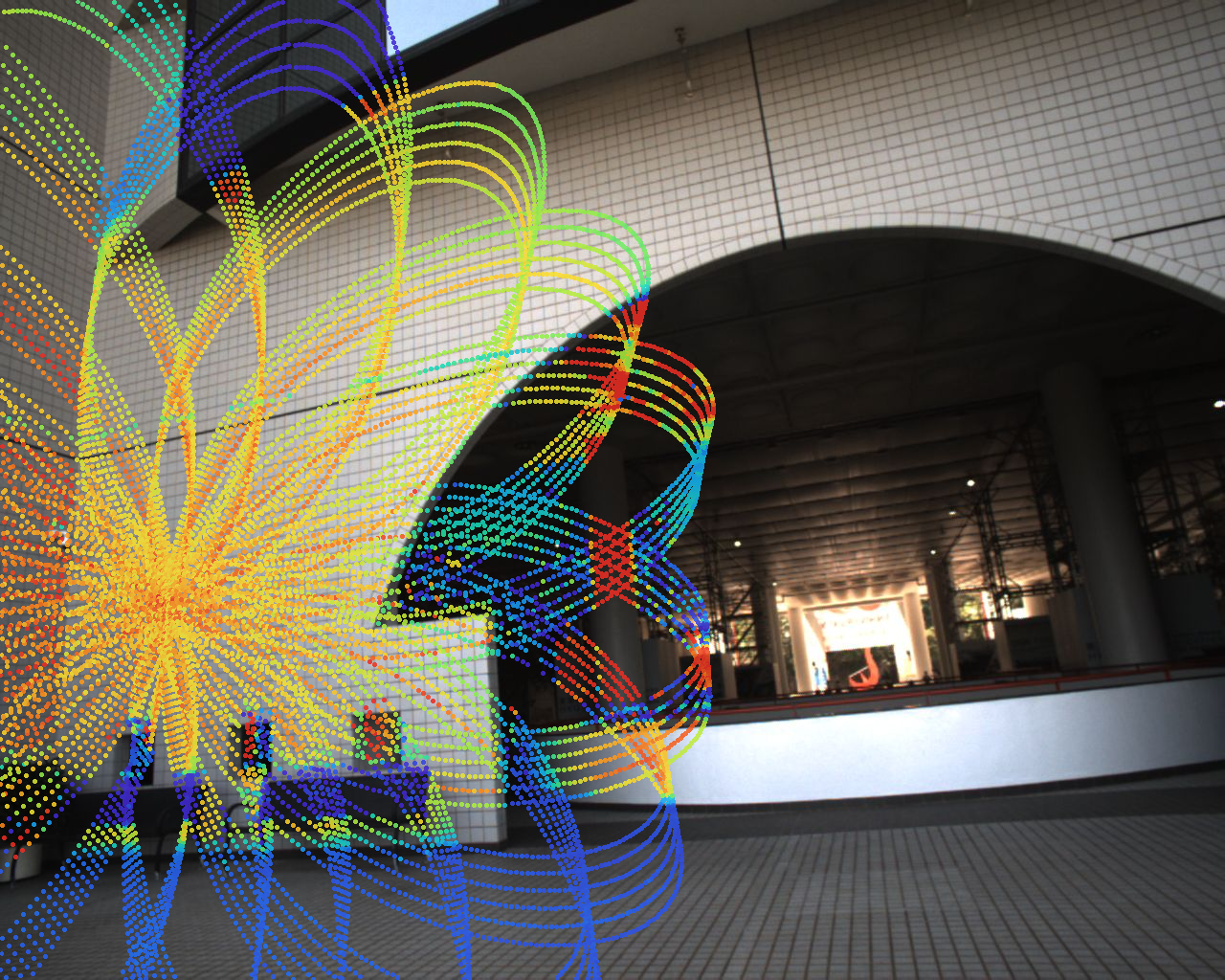} \\[-0.5mm]
        {\scriptsize (a) Ground Truth} &
        {\scriptsize (b) 2D3D-MATR} &
        {\scriptsize (c) DUSt3R} &
        {\scriptsize (d) LiV3R(Ours)} \\[1mm]
        \multicolumn{4}{c}{\scriptsize Scene 3} \\[-1mm]
        \includegraphics[width=0.235\columnwidth]{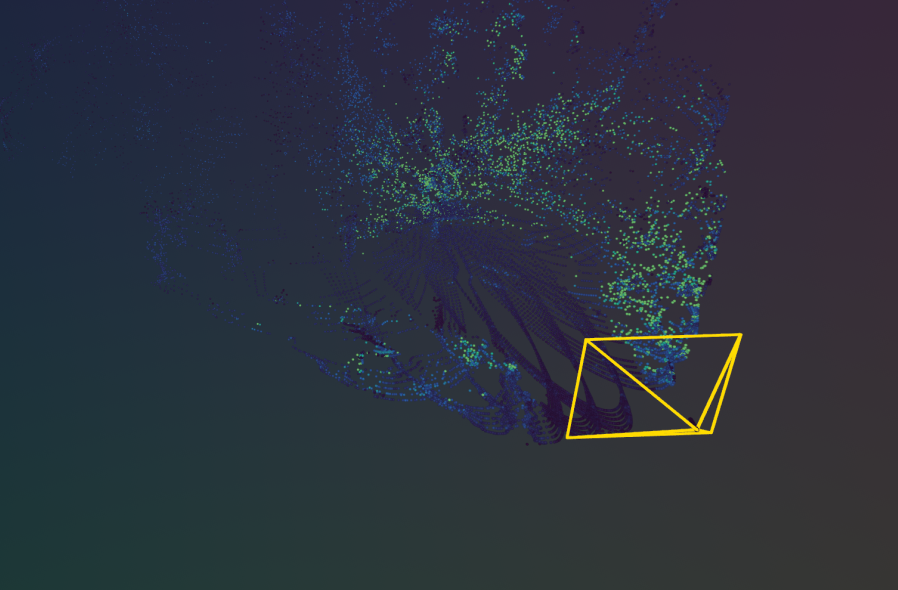} &
        \includegraphics[width=0.235\columnwidth]{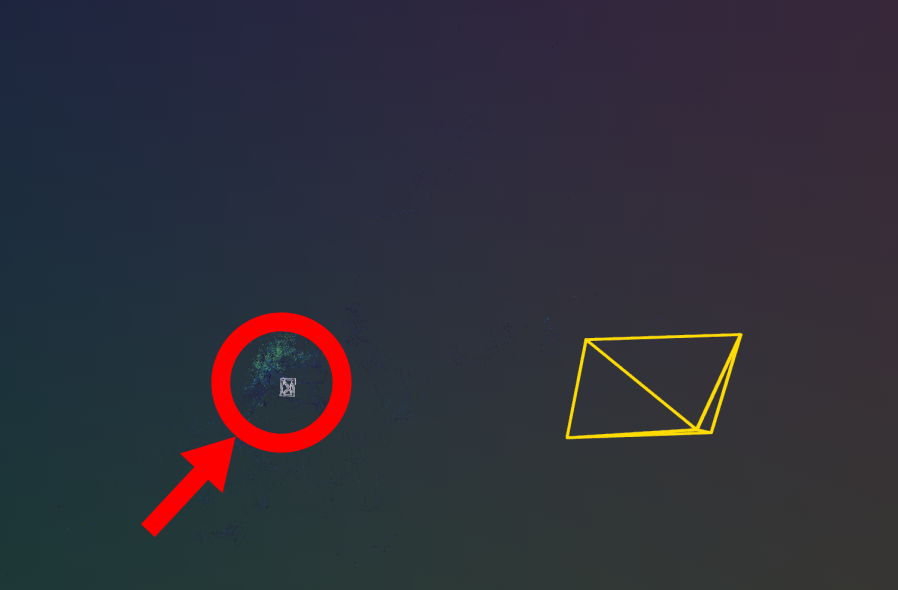} &
        \includegraphics[width=0.235\columnwidth]{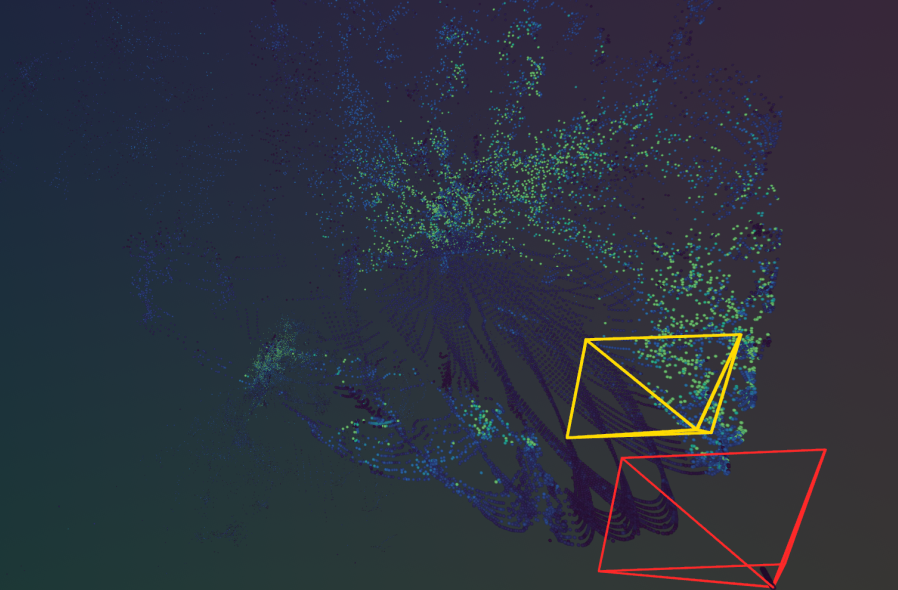} &
        \includegraphics[width=0.235\columnwidth]{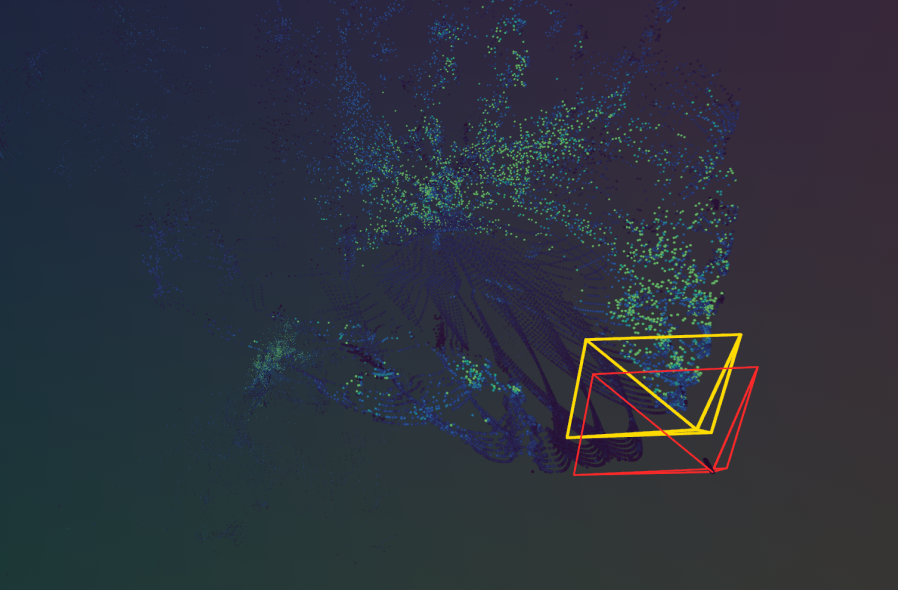} \\[-1mm]
        \includegraphics[width=0.235\columnwidth]{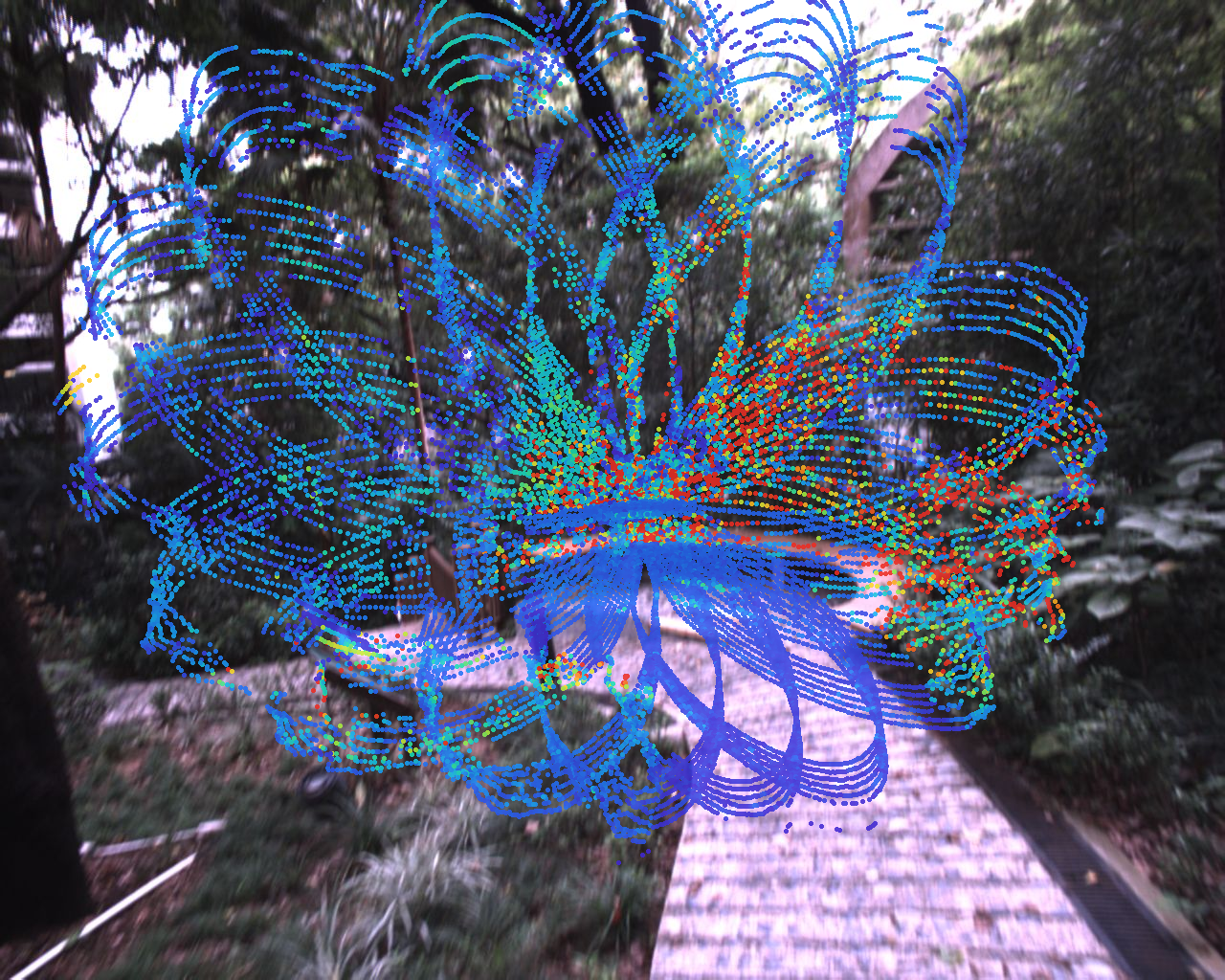} &
        \includegraphics[width=0.235\columnwidth]{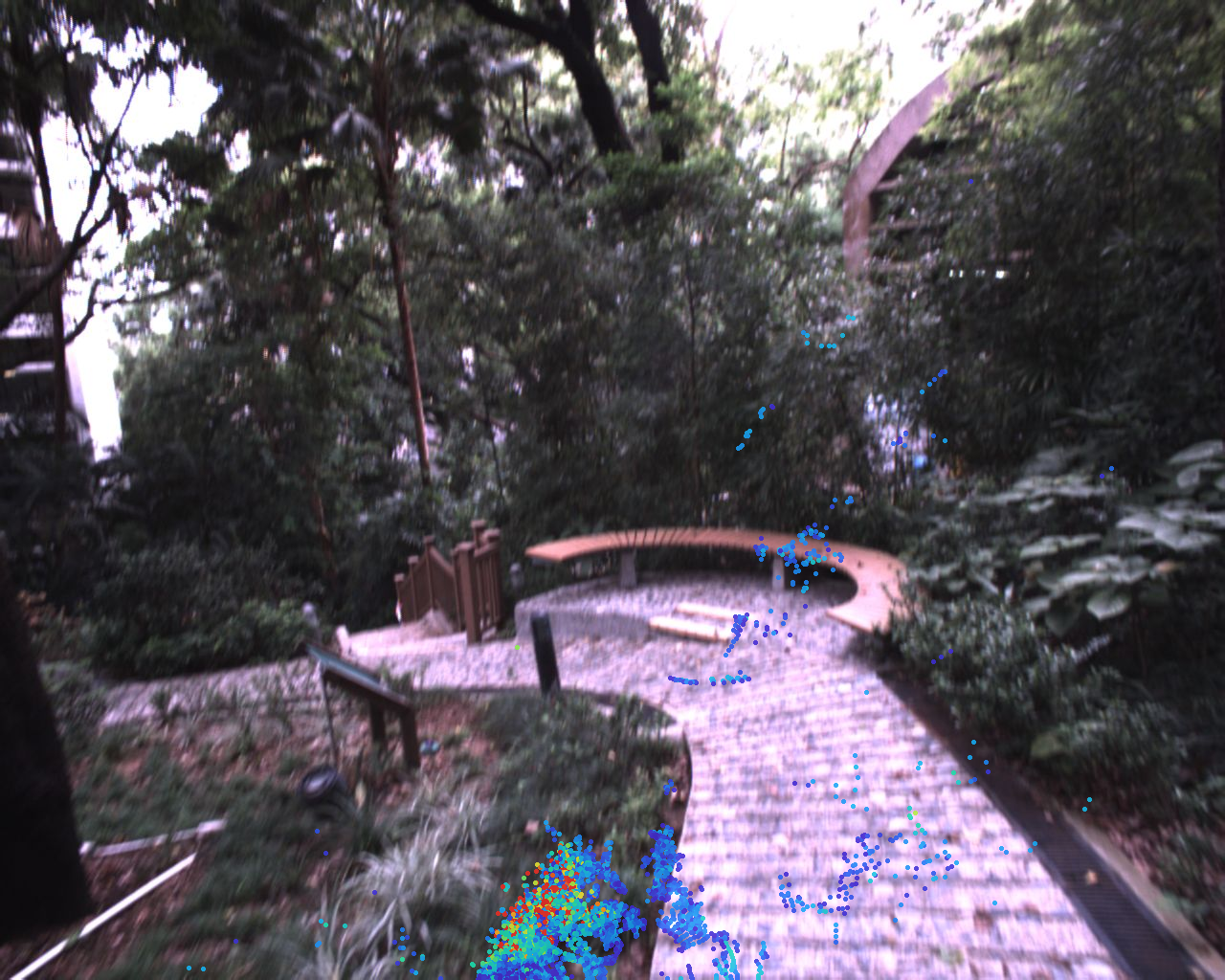} &
        \includegraphics[width=0.235\columnwidth]{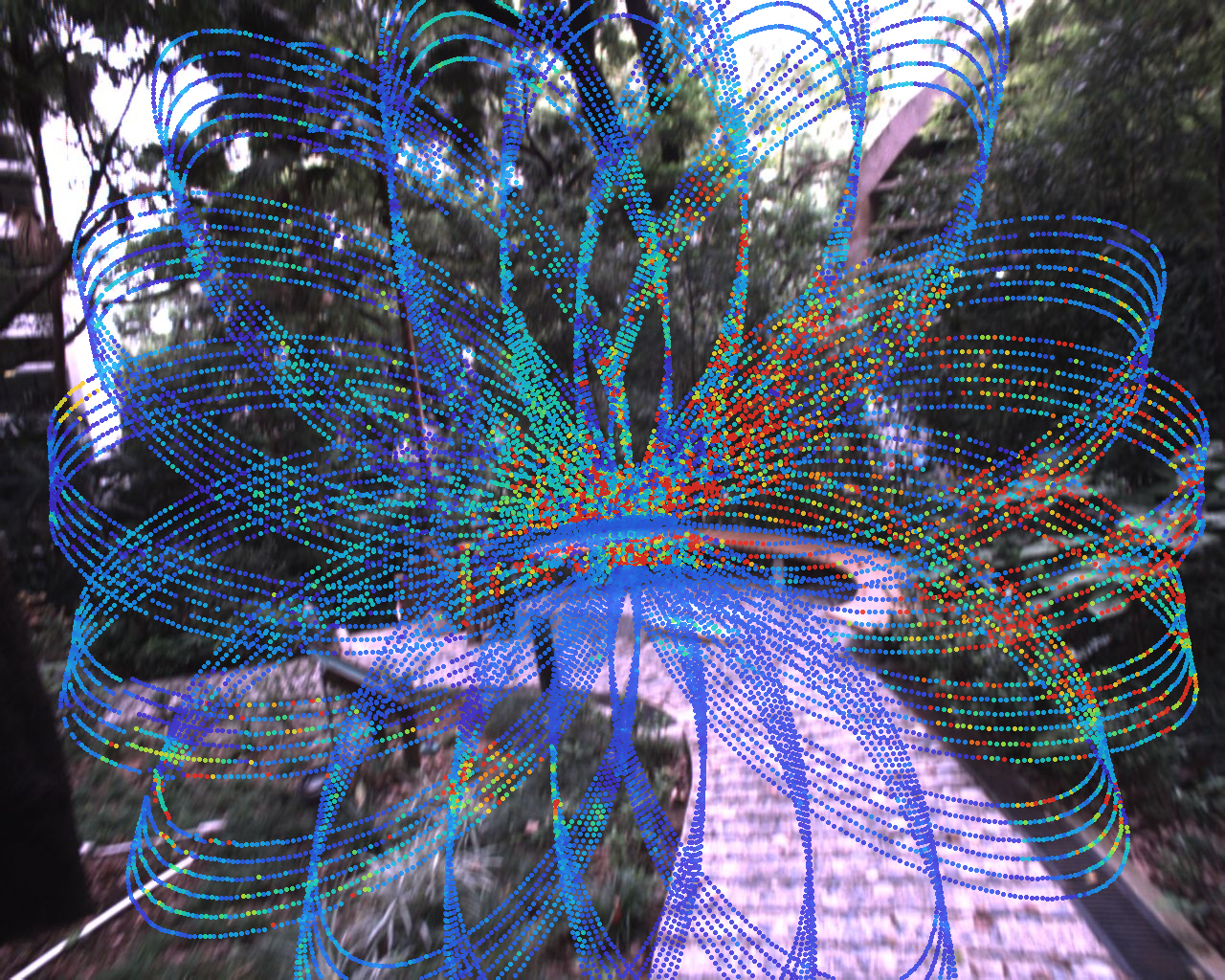} &
        \includegraphics[width=0.235\columnwidth]{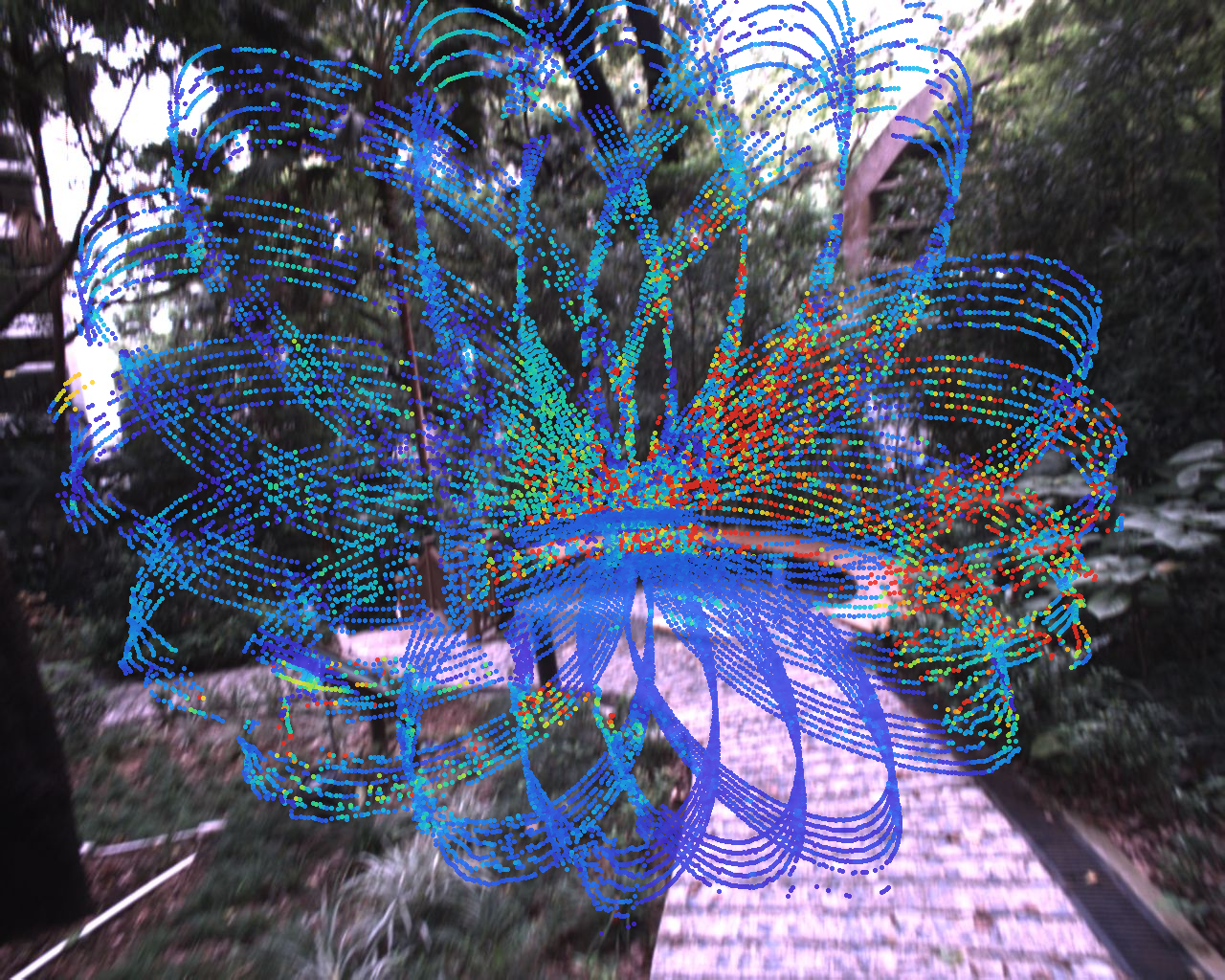} \\[-0.5mm]
        {\scriptsize (a) Ground Truth} &
        {\scriptsize (b) 2D3D-MATR} &
        {\scriptsize (c) DUSt3R} &
        {\scriptsize (d) LiV3R(Ours)}
    \end{tabular}
    \caption{Qualitative comparison of I2P registration results for 2D3D-MATR, DUSt3R, and our method across different scenes. The top row shows the estimated LiDAR poses in 3D, with ground-truth poses in yellow and estimates in red, while the bottom row shows point clouds projected onto the camera images using the estimated poses. The baselines perform well in Scene 1 with large camera-LiDAR overlap, but degrade in low-overlap or vegetation-rich Scenes 2 and 3, whereas our method remains stable across all scenes.}
    \label{fig:i2p_qualitative_multi_scene}
\end{figure}
\begin{table*}[t]
\centering
\vspace{0.5em}
\caption{Metric-scale point cloud to point cloud registration accuracy on R$^3$LIVE under different target overlap ratios. RRE/RTE are means over recalled pairs. RR uses thresholds $\tau_R=20^\circ$ and $\tau_t=10$~m.}
\label{tab:l2l_avia_all_overlaps_metric_registration_tau20_tau10}
\scriptsize
\setlength{\tabcolsep}{2pt}
\resizebox{0.885\textwidth}{!}{%
\begin{tabular}{lcrrrrrrrrrrrr}
\toprule
 & & \multicolumn{3}{c}{GeoTransformer} & \multicolumn{3}{c}{RegTR} & \multicolumn{3}{c}{VGICP} & \multicolumn{3}{c}{LiV3R(Ours)} \\
\cmidrule(lr){3-5} \cmidrule(lr){6-8} \cmidrule(lr){9-11} \cmidrule(lr){12-14}
Sequence & Overlap & RRE [$^\circ$] $\downarrow$ & RTE [m] $\downarrow$ & RR [\%] $\uparrow$ & RRE [$^\circ$] $\downarrow$ & RTE [m] $\downarrow$ & RR [\%] $\uparrow$ & RRE [$^\circ$] $\downarrow$ & RTE [m] $\downarrow$ & RR [\%] $\uparrow$ & RRE [$^\circ$] $\downarrow$ & RTE [m] $\downarrow$ & RR [\%] $\uparrow$ \\
\midrule
\multirow{3}{*}{hku\_campus\_seq\_00} & 0.8 & \underline{0.43} & \underline{0.08} & \textbf{99.90} & -- & -- & 0.00 & \textbf{0.23} & \textbf{0.03} & \underline{99.50} & 1.20 & 0.13 & 99.11 \\
 & 0.5 & \textbf{1.98} & \underline{0.49} & \textbf{95.98} & -- & -- & 0.00 & \underline{2.35} & 1.06 & \underline{93.36} & 2.66 & \textbf{0.47} & 92.12 \\
 & 0.1 & \textbf{8.57} & \textbf{3.27} & \underline{6.40} & -- & -- & 0.00 & 11.91 & 8.96 & 0.45 & \underline{9.16} & \underline{3.34} & \textbf{27.96} \\
\cmidrule(lr){1-14}
\multirow{3}{*}{hku\_campus\_seq\_01} & 0.8 & \underline{0.51} & \underline{0.10} & 97.20 & -- & -- & 0.00 & \textbf{0.21} & \textbf{0.04} & \underline{97.23} & 1.37 & 0.19 & \textbf{97.69} \\
 & 0.5 & \underline{1.08} & \textbf{0.28} & 93.05 & -- & -- & 0.00 & \textbf{1.03} & \underline{0.48} & \underline{93.61} & 2.26 & 0.55 & \textbf{97.56} \\
 & 0.1 & \textbf{6.70} & \textbf{3.44} & \underline{19.05} & -- & -- & 0.00 & 8.92 & 6.72 & 2.97 & \underline{7.70} & \underline{3.65} & \textbf{57.71} \\
\cmidrule(lr){1-14}
\multirow{3}{*}{hku\_campus\_seq\_02} & 0.8 & \underline{0.63} & \underline{0.14} & \underline{97.92} & -- & -- & 0.00 & \textbf{0.46} & \textbf{0.10} & 97.89 & 1.42 & 0.18 & \textbf{99.56} \\
 & 0.5 & \textbf{1.93} & \textbf{0.42} & \underline{95.49} & -- & -- & 0.00 & \underline{2.27} & 0.92 & 93.85 & 2.69 & \underline{0.54} & \textbf{95.93} \\
 & 0.1 & \underline{9.61} & \textbf{3.60} & \underline{4.10} & -- & -- & 0.00 & 14.05 & 7.72 & 0.68 & \textbf{8.99} & \underline{4.98} & \textbf{29.12} \\
\cmidrule(lr){1-14}
\multirow{3}{*}{hku\_campus\_seq\_03} & 0.8 & \underline{0.60} & \textbf{0.12} & 96.19 & -- & -- & 0.00 & \textbf{0.49} & \underline{0.13} & \underline{98.67} & 1.39 & 0.17 & \textbf{99.60} \\
 & 0.5 & \underline{2.15} & \textbf{0.51} & 92.26 & -- & -- & 0.00 & \textbf{2.04} & 1.13 & \underline{92.73} & 2.75 & \underline{0.63} & \textbf{94.34} \\
 & 0.1 & \underline{9.04} & \textbf{3.54} & \underline{5.08} & -- & -- & 0.00 & 9.81 & 8.59 & 0.52 & \textbf{8.79} & \underline{4.04} & \textbf{33.20} \\
\cmidrule(lr){1-14}
\multirow{3}{*}{hku\_park\_00} & 0.8 & \underline{0.48} & \underline{0.07} & 99.43 & -- & -- & 0.00 & \textbf{0.23} & \textbf{0.02} & \textbf{99.82} & 1.36 & 0.11 & \underline{99.69} \\
 & 0.5 & \underline{1.43} & \underline{0.22} & \underline{96.40} & -- & -- & 0.00 & \textbf{0.70} & \textbf{0.17} & \textbf{96.80} & 2.81 & 0.29 & 92.45 \\
 & 0.1 & \textbf{9.68} & \textbf{3.19} & \underline{4.83} & -- & -- & 0.00 & 13.20 & 6.92 & 0.57 & \underline{10.95} & \underline{3.61} & \textbf{29.18} \\
\cmidrule(lr){1-14}
\multirow{3}{*}{hku\_park\_01} & 0.8 & \underline{0.67} & \underline{0.11} & \underline{97.15} & -- & -- & 0.00 & \textbf{0.25} & \textbf{0.03} & \textbf{99.09} & 1.49 & 0.16 & 95.05 \\
 & 0.5 & \underline{1.39} & \underline{0.24} & \underline{97.35} & -- & -- & 0.00 & \textbf{0.85} & \textbf{0.17} & \textbf{98.23} & 2.15 & 0.29 & 96.44 \\
 & 0.1 & \underline{8.70} & \textbf{2.96} & \underline{9.00} & -- & -- & 0.00 & \textbf{8.35} & 8.26 & 4.10 & 9.97 & \underline{3.65} & \textbf{30.10} \\
\cmidrule(lr){1-14}
\multirow{3}{*}{hkust\_campus\_00} & 0.8 & \underline{0.40} & \underline{0.10} & \underline{99.73} & -- & -- & 0.00 & \textbf{0.16} & \textbf{0.02} & \textbf{99.87} & 1.30 & 0.20 & 99.70 \\
 & 0.5 & \underline{1.01} & \textbf{0.29} & 97.17 & -- & -- & 0.00 & \textbf{0.77} & 0.53 & \underline{97.54} & 1.93 & \underline{0.41} & \textbf{98.15} \\
 & 0.1 & \underline{7.35} & \textbf{2.88} & \underline{10.67} & 16.23 & 5.52 & 0.10 & 11.15 & 7.34 & 1.05 & \textbf{6.69} & \underline{3.63} & \textbf{52.10} \\
\cmidrule(lr){1-14}
\multirow{3}{*}{hkust\_campus\_01} & 0.8 & \underline{0.44} & \underline{0.09} & 99.68 & -- & -- & 0.00 & \textbf{0.19} & \textbf{0.03} & \underline{99.73} & 1.33 & 0.21 & \textbf{99.93} \\
 & 0.5 & \underline{1.15} & \textbf{0.31} & 97.07 & -- & -- & 0.00 & \textbf{0.83} & \underline{0.42} & \underline{97.76} & 2.01 & \underline{0.42} & \textbf{98.91} \\
 & 0.1 & \underline{7.24} & \textbf{2.93} & \underline{9.49} & -- & -- & 0.00 & 8.87 & 8.18 & 1.31 & \textbf{6.31} & \underline{3.99} & \textbf{56.52} \\
\cmidrule(lr){1-14}
\multirow{3}{*}{hkust\_campus\_02} & 0.8 & \underline{0.44} & \underline{0.09} & \underline{99.90} & -- & -- & 0.00 & \textbf{0.17} & \textbf{0.03} & \textbf{99.98} & 1.34 & 0.23 & \underline{99.90} \\
 & 0.5 & \textbf{0.76} & \textbf{0.18} & \underline{95.24} & -- & -- & 0.00 & \underline{1.04} & \underline{0.26} & 95.12 & 1.83 & 0.32 & \textbf{99.60} \\
 & 0.1 & \textbf{7.81} & \textbf{2.65} & \underline{15.64} & -- & -- & 0.00 & 10.74 & 8.28 & 0.88 & \underline{9.34} & \underline{4.54} & \textbf{39.76} \\
\bottomrule
\end{tabular}
}
\end{table*}
\indent Tab.~\ref{tab:i2p_avia_1200000000ns_metric_registration} presents the evaluation results, and Fig.~\ref{fig:i2p_qualitative_multi_scene} shows the result of visualization in three scenes.
Among the two baseline methods designed for I2P task, FreeReg achieved a relatively high RR, indicating that estimates with large registration errors are relatively limited.
However, both of the RRE and RTE remain relatively large, suggesting limited pose estimation accuracy.
In contrast, 2D3D-MATR shows a considerably lower RR yet achieves relatively better result on the recalled pairs.
For the visual feed-forward transformer models, MapAnything suffers a degradation in accuracy on this benchmark due to the difference of appearance between LiDAR and camera data, whereas DUSt3R achieves consistently high pose estimation accuracy across almost all sequence.
Additionally, DUSt3R also achieved the second-highest RR, despite not being fine-tuned specifically for the I2P task.\\
\indent Compared to the baseline methods, our method achieved high accuracy especially in RRE.
Furthermore, although the proposed method tends to yield slightly higher RTE than 2D3D-MATR and DUSt3R, it still achieved competitive translation estimation accuracy.
For RR, the proposed method achieved the best performance across all sequences, indicating that it can maintain stable registration performance over a wide range of input pairs without substantial degradation, even under cross-modal conditions.
This result indicates that the proposed method achieves cross-modal generalization using only a limited amount of real LiDAR data, enabled by pretraining on pseudo-LiDAR data.\\
\begin{table*}[t]
\centering
\caption{Proposal ablation on R$^3$LIVE I2P (1.2~s time offset). RRE/RTE are means over recalled pairs. RR uses thresholds $\tau_R=10^\circ$ and $\tau_t=5$~m.}
\label{tab:i2p_avia_1200000000ns_proposal_ablation}
\scriptsize
\setlength{\tabcolsep}{2pt}
\resizebox{\textwidth}{!}{%
\begin{tabular}{lrrrrrrrrrrrrrrr}
\toprule
& \multicolumn{3}{c}{Naive Training} & \multicolumn{3}{c}{Independent Mask Encoder} & \multicolumn{3}{c}{Joint Mask Encoder} & \multicolumn{3}{c}{Direct Point Encoder} & \multicolumn{3}{c}{LiDAR Encoder} \\
\cmidrule(lr){2-4} \cmidrule(lr){5-7} \cmidrule(lr){8-10} \cmidrule(lr){11-13} \cmidrule(lr){14-16}
Sequence & RRE [$^\circ$] $\downarrow$ & RTE [m] $\downarrow$ & RR [\%] $\uparrow$ & RRE [$^\circ$] $\downarrow$ & RTE [m] $\downarrow$ & RR [\%] $\uparrow$ & RRE [$^\circ$] $\downarrow$ & RTE [m] $\downarrow$ & RR [\%] $\uparrow$ & RRE [$^\circ$] $\downarrow$ & RTE [m] $\downarrow$ & RR [\%] $\uparrow$ & RRE [$^\circ$] $\downarrow$ & RTE [m] $\downarrow$ & RR [\%] $\uparrow$ \\
\midrule
hku\_campus\_seq\_00 & 4.49 & 2.61 & \underline{79.35} & \underline{4.48} & 2.63 & 77.41 & \textbf{4.27} & 2.63 & \textbf{81.05} & 4.97 & \underline{1.86} & 57.61 & 4.54 & \textbf{1.84} & 76.51 \\
hku\_campus\_seq\_01 & \underline{4.71} & 3.04 & 57.17 & \underline{4.71} & 3.01 & 59.91 & \textbf{4.34} & 3.03 & \underline{68.88} & 5.45 & \underline{2.34} & 53.23 & 4.73 & \textbf{2.13} & \textbf{83.18} \\
hku\_campus\_seq\_02 & \underline{4.69} & 2.74 & 81.79 & 4.77 & 2.66 & 78.86 & \textbf{4.44} & 2.68 & \underline{82.85} & 5.35 & \underline{1.91} & 59.37 & 4.76 & \textbf{1.58} & \textbf{87.22} \\
hku\_campus\_seq\_03 & \underline{4.30} & 2.85 & \underline{85.93} & 4.40 & 2.82 & 80.12 & \textbf{4.06} & 2.90 & \textbf{86.86} & 5.34 & \textbf{1.83} & 59.53 & 4.90 & \underline{1.88} & 80.06 \\
hku\_park\_00 & 5.79 & 2.69 & 37.13 & 5.97 & 2.94 & 28.66 & \textbf{5.42} & 2.48 & \textbf{68.56} & \underline{5.47} & \underline{2.12} & 43.12 & 5.52 & \textbf{1.58} & \underline{65.17} \\
hku\_park\_01 & 5.69 & 2.46 & 50.97 & 5.97 & 2.51 & 38.35 & \textbf{5.26} & 2.52 & \underline{62.16} & 5.74 & \underline{1.70} & 44.49 & \underline{5.47} & \textbf{1.48} & \textbf{86.72} \\
hkust\_campus\_00 & \underline{4.62} & 3.08 & 53.66 & 4.71 & 3.07 & 48.31 & \textbf{4.52} & 3.00 & 56.73 & 5.16 & \underline{2.08} & \underline{68.55} & 4.90 & \textbf{2.00} & \textbf{75.61} \\
hkust\_campus\_01 & \underline{5.11} & 3.05 & 54.36 & 5.22 & 3.08 & 48.47 & \textbf{4.99} & 2.95 & 54.72 & 5.44 & \underline{2.20} & \underline{67.57} & 5.25 & \textbf{2.13} & \textbf{73.81} \\
hkust\_campus\_02 & 4.31 & 2.98 & \underline{65.55} & 4.48 & 2.89 & 56.89 & \textbf{4.04} & 2.97 & 60.73 & 5.58 & \textbf{1.80} & 62.19 & \underline{4.05} & \underline{1.91} & \textbf{74.71} \\
\bottomrule
\end{tabular}
}
\end{table*}
\subsection{\textbf{Point Cloud to Point Cloud Registration}}
\label{sec:pointcloud_registration}
We benchmark point cloud registration accuracy using scan pairs with overlap ratios of 0.8, 0.5, and 0.1, for each sequence in R$^3$LIVE\cite{Lin_2022} dataset.
We compared the proposed model with learning-based point cloud registration methods: GeoTransformer\cite{Qin_2022} and RegTR\cite{Yew_2022}; and non-learning based method VGICP\cite{9560835}.
Likewise the image-to-point cloud registration evaluation, we also align the metric scale.\\
\indent Tab.~\ref{tab:l2l_avia_all_overlaps_metric_registration_tau20_tau10} shows results of the point cloud registration benchmark.
The classical optimization-based VGICP achieved high registration accuracy, particularly when the overlap ratio is 50\% or higher.
However, its performance degrades substantially at an overlap ratio of 10\%, where many estimates fall outside the thresholds.
Among the two learning-based methods, GeoTransformer achieved consistently high accuracy across the benchmark. 
In contrast, RegTR produces estimates outside the thresholds for most sequences, resulting in RR of 0.0\% in almost cases.\\
\indent The proposed method achieved competitive registration accuracy when the overlap ratio is 50\% or higher, although its accuracy is slightly lower than that of the strongest optimization- and learning-based baselines.
More importantly, at an overlap ratio of 10\%, the proposed method achieves substantially higher RR across all sequences, demonstrating robust registration capability under severe overlap conditions.
We consider that the visual reasoning capability acquired through large-scale image pretraining contributes to capturing relationships between point clouds even under low-overlap conditions.

\subsection{\textbf{Ablation Study}}
To identify the most effective approach for encoding LiDAR data into the shared representation space, we conduct an ablation study by training five network variants described in Secs.~\ref{sec:lidar_encoder}--\ref{sec:naive_training}.
Specifically, we investigate how point clouds should be represented as input and at which stage the sparsity inherent from LiDAR observations should be introduced into the model.\\
\indent Tab.~\ref{tab:i2p_avia_1200000000ns_proposal_ablation} presents the image-to-point cloud registration results for each model under the same evaluation settings as Sec.\ref{sec:image_point_registration}.
For all variants, the estimated poses are aligned to the metric scale of the real LiDAR observations.
Naive Training achieved relatively favorable results in both RRE and RR.
This suggests that, even without introducing a LiDAR-specific input architecture, the model can adapt to grayscale intensity images during training and acquire features that are sufficiently effective for cross-modal registration.
The Independent Mask Encoder showed the lowest overall performance.
Since the sparsity information is processed by an independent encoder, its spatial resolution is substantially reduced during patch tokenization.
As a result, the sparsity pattern may not be sufficiently preserved for effective I2P registration.
In contrast, the Joint Mask Encoder achieved relatively high performance in both RRE and RR.
This result suggests that directly providing high-resolution mask information together with each input allows the model to distinguish observed and unobserved pixels from the early stages of feature extraction, thereby enabling more effective use of the sparsity structure of the point cloud.
The Direct Point Encoder achieves favorable translation accuracy, while its rotation accuracy tends to be slightly lower than that of the other methods.
This may indicate that directly encoding 3D geometric information is effective for estimating translational components, whereas forming a sufficiently shared representation with image features remains challenging for accurate rotation estimation.\\
\indent The Dedicated LiDAR Encoder achieves favorable RTE and RR across almost all sequences.
Although its RRE is slightly worse than that of the Joint Mask Encoder, it maintains consistently high performance overall.
These results suggest that injecting the sparsity mask at an early stage of the encoding process, while jointly incorporating appearance information from intensity and geometric information from ray and depth, enables the model to effectively exploit complementary cues in sparse LiDAR observations, resulting in the most balanced performance for I2P registration.

\label{sec:ablation}


\section{Conclusion}
\label{sec:conclusion}
In this work, we presented a unified framework for registration of LiDAR and camera data.
Built upon MapAnything\cite{Keetha_2026}, our method extends the architecture to encode both LiDAR geometry and intensity information.
The proposed training procedure with a large scale pseudo LiDAR data and a small amount of real LiDAR data enables cost-effective training.
Experiments on R$^3$LIVE demonstrate competitive performance against task-specific methods across these settings.
Furthermore, our ablation study shows that jointly encoding LiDAR intensity, geometry, and sparsity, while injecting the sparsity mask at an early stage of the encoder, is important for effective LiDAR representation learning.

\bibliographystyle{classes/IEEEtran}
\bibliography{references}

\end{document}